\documentclass{article}
\PassOptionsToPackage{table}{xcolor}
\usepackage[T1]{fontenc}
\usepackage{tracer,times}
\usepackage{amsmath,amssymb,amsfonts}
\usepackage{graphicx}
\usepackage{booktabs,multirow,makecell,array,tabularx}
\usepackage{pifont}
\usepackage[hyphens]{url}
\usepackage[colorlinks=true,allcolors=blue]{hyperref}
\usepackage{xurl}
\usepackage{capt-of}
\usepackage{wrapfig}
\usepackage{float}
\usepackage{etoolbox}
\usepackage{placeins}
\usepackage[table]{xcolor}
\definecolor{rowblue}{RGB}{210,230,250}
\usepackage{fontawesome5}
\definecolor{codepink}{HTML}{FF69B4}
\hypersetup{pdfauthor={},pdftitle={TRACER: Dual Evidence Modeling for Generalizable Image Forgery Detection}}
\makeatletter
\patchcmd{\@maketitle}
  {Anonymous authors\\Paper under double-blind review}
  {\@author}
  {}
  {\PackageError{tracer-authors}{Author block patch failed}{Check the ICLR template version.}}
\makeatother

\title{\centering
\spaceskip=1.3\fontdimen2
\shortstack[l]{TRACER: Dual Evidence Modeling for\\[6pt]
Generalizable Image Forgery detection}}
\author{\begin{minipage}[t]{\dimexpr\textwidth-2\tabcolsep\relax}
    \centering
    Shiyun Lang\textsuperscript{1}\quad Haisu Guan\textsuperscript{1}\quad Yuliang Liu\textsuperscript{1}\\[2pt]
    {\normalfont\textsuperscript{1}Huazhong University of Science and Technology}\\[2pt]
    {\normalfont
  {\normalfont
  \textcolor{black}{\faGithub}\hspace{0.18em}Code:
  {\hypersetup{urlcolor=codepink}%
   \url{https://github.com/LangShiyun/TRACER}}%
}
}\\[2pt]
    {\normalfont\{shiyunlang, ylliu\}@hust.edu.cn}
\end{minipage}}

\renewcommand{\iclrruler}[1]{}
\renewcommand{\headrulewidth}{0pt}

\makeatletter
\newdimen\tracer@firstpageextra
\advance\topmargin by -\tracer@firstpageextra
\advance\textheight by \tracer@firstpageextra
\AddToHookNext{shipout/after}{%
  \global\advance\topmargin by \tracer@firstpageextra
  \global\advance\textheight by -\tracer@firstpageextra
  \global\@colht=\textheight
  \global\@colroom=\textheight
  \global\vsize=\textheight
}
\makeatother

\begin{document}

\setcounter{footnote}{1}
\maketitle
\fancyhead{}
\suppressfloats[t]

\begin{abstract}
Recent advances in image generation and editing have led to increasingly diverse and realistic image forgeries, making reliable detection more challenging.
However, existing forensic methods are typically designed for specific forgery forms and rely on type-specific artifacts, such as boundary and noise inconsistencies in locally manipulated images or structural and frequency irregularities in AI-generated images, making them difficult to extend to other forgery scenarios.
To address this limitation, we propose \textbf{TRACER}, a generalizable image forgery detection framework for diverse forgery forms. Our key insight is that forgery processes introduce anomalous deviations from real-image distributions, \textcolor{black}{which we aim to capture jointly from fine-grained and logical views}.
Accordingly, TRACER adopts a dual-stream architecture that models each evidence view with a dedicated stream. To promote their collaboration, Bidirectional Evidence Sharing facilitates information exchange between streams, while Hybrid Layer Interaction controls where such exchange occurs across feature depths. Progressive Evidence Training then gradually activates cross-stream interaction.
Across benchmarks covering several forgery scenarios, TRACER achieves state-of-the-art performance, improving average evidence localization mIoU by 8.5\% and judgment accuracy by 21.7\%. It also reaches 93.6\% zero-shot accuracy on synthetic images and videos from recent generators. These results show the potential of dual evidence modeling for accurate and generalizable image forgery detection.
\end{abstract}

\section{Introduction}

Recent advances in image generation models \citep{openai2026gptimage2} and editing techniques \citep{wang2025seededit3} have broadened the forms of image forgery.
Beyond conventional splicing \citep{kwon2021catnet}, modern forgeries may involve generative editing \citep{wang2025seededit3}, full synthesis \citep{openai2026gptimage2}, or combinations of these techniques.
These advances have made forged content easier to produce but harder to verify, increasing risks of misinformation, fraud, and erosion of trust in digital media.
Therefore, a unified detection framework must handle image forgeries produced through diverse forgery processes, while providing concrete and intuitive reasons for authenticity assessment.

\begin{figure}[t]
    \centering
    \setlength{\abovecaptionskip}{2pt}
    \includegraphics[width=\linewidth]{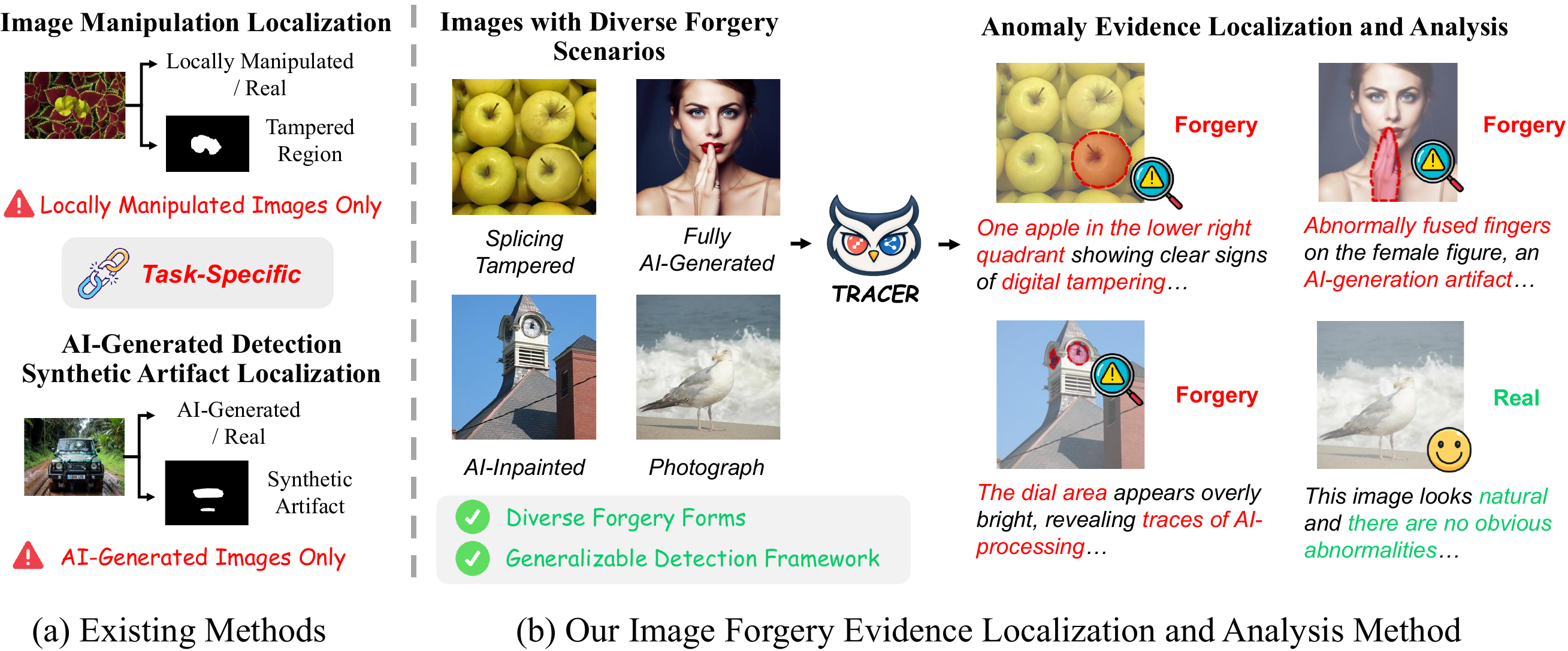}
    \vspace{-10pt}
    \caption{Comparison of image forgery detection frameworks.
(a) Existing methods are typically designed for predefined forgery types.
(b) TRACER provides a unified framework that jointly localizes anomaly evidence and performs authenticity assessment in images from diverse forgery scenarios.}
    \label{fig:overall}
    \vspace{-10pt}
\end{figure}

Existing methods typically target specific forgery forms and formulate them as separate detection tasks. Image manipulation localization methods \citep{guillaro2023trufor,kwon2025safire} focus on anomalies within tampered regions of locally manipulated images, such as manipulation traces reflected in pixel-level inconsistencies. AI-generated image detectors \citep{wang2020cnnspot,karageorgiou2025spai} capture synthetic-specific artifacts to distinguish generated images from real ones, often relying on image-level classification. To improve interpretability, recent work \citep{kang2025legion} further makes such cues explicit by localizing visual artifacts or logical inconsistencies in fully AI-generated images.
Recent unified detection methods \citep{huang2024sida, du2026sica} attempt to handle multiple forgeries, but remain dependent on predefined categories or domain-specific anomalies, limiting their generalization beyond known forgery processes.
As summarized in Fig.~\ref{fig:overall}(a), these methods capture anomalies characteristic of particular forgery types, limiting their generalization to diverse and previously unseen generation and manipulation processes.

To achieve more generalizable detection, we seek a common perspective by focusing on the intrinsic properties shared across forgery processes. Without relying on predefined forgery types, we formulate detection as a unified question: \textit{Does this image contain anomaly evidence suggesting that it may be forged?} Despite the diversity of forgery processes, forged images consistently introduce anomalous deviations from the distribution of authentic images, which serve as shared evidence for detection. Based on this observation, we formulate \textbf{Image Forgery Evidence Localization and Analysis}, a new task for identifying and analyzing forgery-related anomaly evidence to enable more generalizable detection across diverse forgery forms.

\begin{wrapfigure}{r}{0.4\linewidth}
\vspace{-9pt}
\centering
\includegraphics[width=\linewidth]{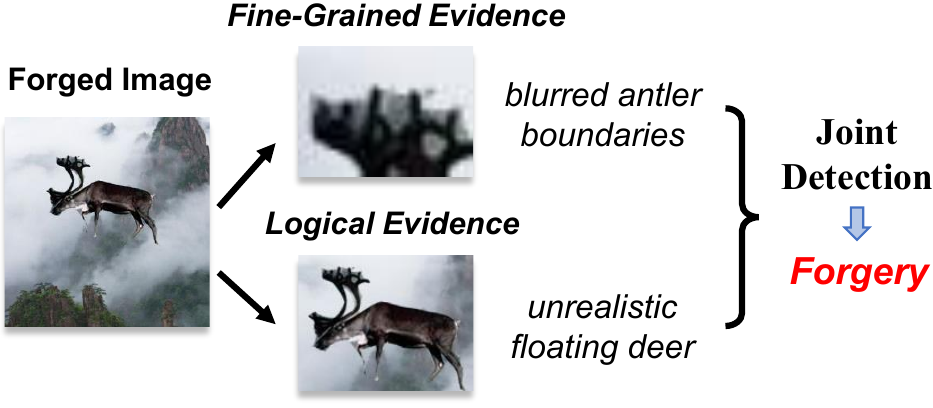}
\setlength{\abovecaptionskip}{2pt}
\setlength{\belowcaptionskip}{0pt}
\vspace{-6pt}
\caption{Joint detection of forged images from two anomaly evidence views.}
\label{fig:two_cues}
\vspace{-4pt}
\end{wrapfigure}
However, anomaly evidence can appear at different levels and spatial scales, making it difficult to model within a single framework.
\textcolor{black}{We focus on two main anomaly views}, as illustrated in Fig.~\ref{fig:two_cues}: (i) \textit{fine-grained evidence}, including unnatural boundaries, texture discontinuities, and noise mismatches, (ii) \textit{logical evidence}, such as implausible relations, distorted structures and physical inconsistencies.
The former is often subtle and requires dense spatial modeling, whereas the latter requires broader contextual reasoning about objects and scene relations.
These evidence views capture different aspects of forgery anomalies and are not completely independent. Their inherent relationship can provide additional context across views and improve evidence representation. Therefore, detection requires not only dedicated modeling of each evidence view, but also mechanisms to leverage the relationship between them.

To this end, we propose \textbf{\textit{TRACER}}, an end-to-end dual-stream framework with a fine-grained evidence stream and a logical evidence stream, each capturing anomalies from its corresponding view. To support more comprehensive evidence modeling, cross-stream modules exchange information at selected feature levels, while training gradually strengthens the interaction between evidence streams. Finally, the framework produces an evidence mask together with an authenticity judgment and analysis. Extensive experiments across diverse forgery forms show that TRACER achieves state-of-the-art performance and strong zero-shot generalization.

\begin {itemize}

\item We formulate \textit{Image Forgery Evidence Localization and Analysis}, an evidence-centered task that supports image detection across diverse forms of forgery.

\item We propose \textit{TRACER}, a dual-stream framework that captures fine-grained and logical evidence. \textit{Bidirectional Evidence Sharing} supports information exchange between the two streams, while \textit{Hybrid Layer Interaction} applies this exchange at selected feature levels.

\item We introduce \textit{Progressive Evidence Training}, which gradually activates cross-stream interaction and then strengthens the model's localization and analysis capabilities.

\item Extensive experiments across diverse forgery scenarios show that TRACER achieves state-of-the-art performance. It improves average localization mIoU by 8.5\% and authenticity judgment accuracy by 21.7\%, achieving 94.3\% accuracy on images generated by GPT Image 2, showing strong generalization to unseen generators.

\end {itemize}

\section{Related Work}

\paragraph{Image Manipulation Detection and Localization.}
Image manipulation detection and localization aim to determine whether an image has been locally altered and to locate manipulated regions.
Early methods target specific traces, such as copy-move duplication \citep{he2023deepcrossscale} or JPEG inconsistencies \citep{kwon2021catnet}, while later approaches combine noise, boundary, and content cues for broader manipulation localization \citep{chen2021mvss,guillaro2023trufor}.
Recent methods extend beyond binary masks, with SAFIRE \citep{kwon2025safire} groups pixels by source for richer forgery analysis, while FakeShield \citep{xu2024fakeshield} and ForgeryGPT \citep{zhang2024forgerygpt} further provide visual explanations.
However, these methods remain tailored to local manipulation and centered on capturing manipulation-specific traces, limiting transfer to fully synthetic images.

\paragraph{AI-Generated Image Detection and Localization.}
AI-generated image detection is commonly formulated as a whole-image classification task that determines whether an image is real or synthetic.
Early methods exploit generator artifacts \citep{wang2020cnnspot} or diffusion reconstruction errors \citep{wang2023dire}, while later work targets more general visual and statistical anomalies for unseen generators \citep{ojha2023universal,yan2024aide,karageorgiou2025spai}.
FakeVLM \citep{wen2025fakevlm} and AIGI-Holmes \citep{zhou2025aigiholmes} provide textual explanations, helping users assess the supporting evidence. LEGION \citep{kang2025legion} further proposes to segment anomalous artifact regions caused by image synthesis. This approach makes the evidence for synthetic image detection explicit and visually interpretable.
However, because these methods are designed for fully synthetic images, they are not well suited to locally manipulated or generatively edited images.

\paragraph{Unified Detection Across Diverse Forgery Forms.}
Only a few studies have explored unified detection across diverse forgery forms. SIDA \citep{huang2024sida} explores multi-class forgery recognition, but remains constrained by predefined categories and localizes only tampered regions. SICA \citep{du2026sica} unifies judgment across forensic domains, but only provides image-level real/fake scores without explicit localization or explanation. UniShield \citep{huang2026unishield} uses domain routing and specialized experts, but its unification remains dependent on predefined domains and specialized models, with inconsistent capabilities. More broadly, these approaches still tend to rely on anomalies specific to particular forgery types, rather than broadly shared forgery anomaly. Overall, there remains a lack of a generalizable framework that jointly performs authenticity judgment, localization, and analysis across diverse and unknown forgery processes.

\section{Method}

In this section, we present TRACER, a dual-stream framework for image forgery evidence localization and analysis. We first define the task formulation. Then We describe the overall architecture, followed by Bidirectional Evidence Sharing (BES) and Hybrid Layer Interaction, which govern how and where information is exchanged between the streams. Finally, we introduce Progressive Evidence Training to gradually activate cross-stream interaction during training.

\subsection{Task Definition}

Given an image $I \in \mathbb{R}^{H \times W \times 3}$ that may have undergone unknown manipulations, the task is to localize anomaly evidence while producing a natural-language response comprising an authenticity judgment and anomaly analysis.
The task is formally defined as follows:
\begin{equation}
(\hat{\mathbf{M}}, \hat{\mathbf{r}})
= F_{\theta}(I),
\label{eq:task_definition}
\end{equation}
where $\hat{\mathbf{M}}$ is the predicted mask, $\hat{\mathbf{r}}$ is the generated judgment and analysis, $F_{\theta}$ is the model.

Together, $\hat{\mathbf{M}}$ and $\hat{r}$ provide a comprehensive forgery assessment from spatial and semantic perspectives.
Specifically, $\hat{\mathbf{M}}$ highlights visually perceptible anomalous regions, including manipulated regions (e.g., splicing) and regions exhibiting physical inconsistencies or implausible relations (e.g., full AI-generation). For authentic images, $\hat{\mathbf{M}}$ approximates an all-zero mask. Complementarily, $\hat{r}$ provides a holistic authenticity judgment and describes broader or subtler inconsistencies that are difficult to represent spatially.
In this way, our formulation supports generalizable detection across diverse forms of forgery, rather than being tailored to a single forgery form.

\subsection{Architecture Overview}

\begin{figure}[t]
    \centering
    \includegraphics[width=1.0\textwidth]{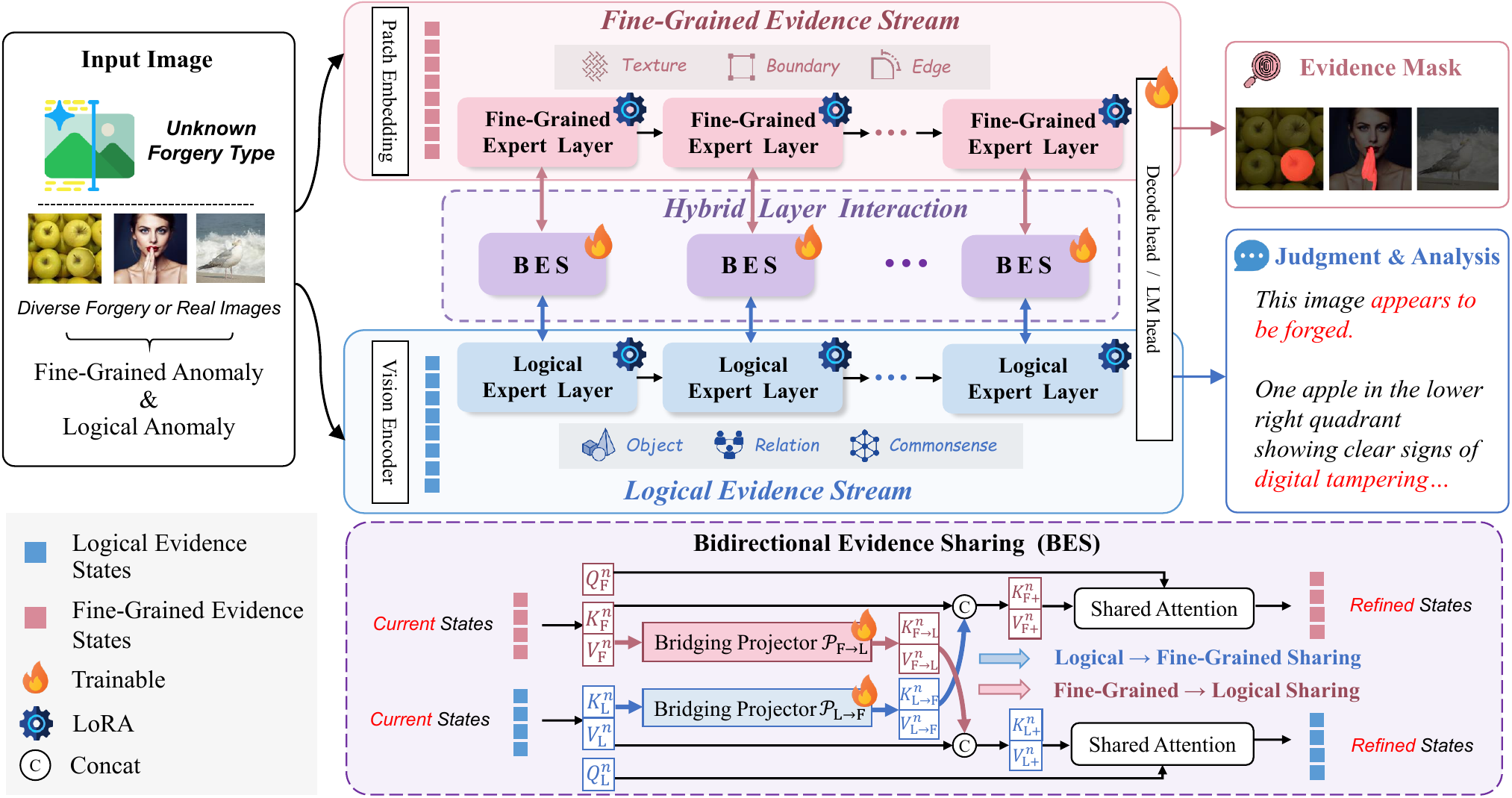}
    \caption{Overview of the proposed TRACER framework. TRACER contains a fine-grained evidence stream and a logical evidence stream. BES enables information exchange by allowing each stream to incorporate projected key-value states from the other, while Hybrid Layer Interaction determines the layer pairs at which this exchange occurs.}
    \label{fig:framework}
\end{figure}

As shown in Fig.~\ref{fig:framework}, TRACER consists of a fine-grained evidence stream and a logical evidence stream, each comprising a sequence of evidence expert layers. The fine-grained evidence stream employs SAM-based fine-grained experts \citep{kirillov2023segment}, which provide dense spatial representations and are intended to model local forensic cues, such as boundary artifacts and texture inconsistencies.
The logical evidence stream uses VLM-based logical experts \citep{qwen3vl} to obtain contextual representations of objects and their relations, capturing anomalies such as distorted structures and implausible interactions.
To support more comprehensive evidence modeling, TRACER uses Bidirectional Evidence Sharing to exchange information between the two streams. Hybrid Layer Interaction determines the feature depths at which information is exchanged. After the final interaction layer, the model outputs the evidence mask and the language response containing the authenticity judgment and analysis.

\subsection{Bidirectional Evidence Sharing}

To enable the two streams to collaboratively model forgery evidence while preserving each stream's distinct objective, we introduce Bidirectional Evidence Sharing (BES) to exchange information between layers of the two streams. Specifically, each stream retains its own queries while attending to both its native key-value states and the projected key-value states from the other stream, enriching its attention context. As the two streams capture different evidence views, each gains richer context to model its own evidence. This provides the fine-grained stream with broader semantic information, while the logical stream gains access to localized visual details.

At an interaction layer $n$, let $H_{\mathrm{F}}^n$ and $H_{\mathrm{L}}^n$ denote the hidden states entering this layer from the fine-grained stream and the logical stream, respectively. Their query, key, and value states are denoted as $(Q_{\mathrm{F}}^n,K_{\mathrm{F}}^n,V_{\mathrm{F}}^n)$ and $(Q_{\mathrm{L}}^n,K_{\mathrm{L}}^n,V_{\mathrm{L}}^n)$. BES employs two learnable bridging projectors $\mathcal{P}_{\mathrm{L}\to\mathrm{F}}$ and $\mathcal{P}_{\mathrm{F}\to\mathrm{L}}$ to map the key-value states of each stream into the hidden space of the other:

\begin{equation}
(K_{\mathrm{L}\to\mathrm{F}}^n,V_{\mathrm{L}\to\mathrm{F}}^n)
= \mathcal{P}_{\mathrm{L}\to\mathrm{F}}(K_{\mathrm{L}}^n,V_{\mathrm{L}}^n),
\quad
(K_{\mathrm{F}\to\mathrm{L}}^n,V_{\mathrm{F}\to\mathrm{L}}^n)
= \mathcal{P}_{\mathrm{F}\to\mathrm{L}}(K_{\mathrm{F}}^n,V_{\mathrm{F}}^n).
\label{eq:bes_bridge}
\end{equation}

The bridged states are then concatenated with the native key-value states of the target stream:

\begin{equation}
K_{\mathrm{F},+}^n = [K_{\mathrm{F}}^n;K_{\mathrm{L}\to\mathrm{F}}^n],
\quad
V_{\mathrm{F},+}^n = [V_{\mathrm{F}}^n;V_{\mathrm{L}\to\mathrm{F}}^n],
\label{eq:bes_memory_f}
\end{equation}
\begin{equation}
K_{\mathrm{L},+}^n = [K_{\mathrm{L}}^n;K_{\mathrm{F}\to\mathrm{L}}^n],
\quad
V_{\mathrm{L},+}^n = [V_{\mathrm{L}}^n;V_{\mathrm{F}\to\mathrm{L}}^n].
\label{eq:bes_memory_l}
\end{equation}

Each stream feeds its native query and the merged key-value states into Shared Attention to obtain the updated hidden state:

\begin{equation}
\tilde{H}_{\mathrm{F}}^n
= \mathrm{SharedAttn}(Q_{\mathrm{F}}^n,K_{\mathrm{F},+}^n,V_{\mathrm{F},+}^n),
\quad
\tilde{H}_{\mathrm{L}}^n
= \mathrm{SharedAttn}(Q_{\mathrm{L}}^n,K_{\mathrm{L},+}^n,V_{\mathrm{L},+}^n).
\label{eq:bes_update}
\end{equation}

The updated states $\tilde{H}_{\mathrm{F}}^n$ and $\tilde{H}_{\mathrm{L}}^n$ are passed to the next layers of their corresponding streams. With this design, BES allows each stream to keep its own evidence extraction path while incorporating key-value states from the other stream to enhance its own representation. As a result, each stream gains richer context for modeling its respective evidence.

\subsection{Hybrid Layer Interaction}

Applying BES densely across many layers allows the two streams to interact frequently, but increases computational cost and may cause excessive coupling between their representations.
In contrast, overly sparse interaction may limit information exchange, while interaction at a single depth may miss relevant features represented at other levels.
Therefore, we introduce Hybrid Layer Interaction to balance interaction frequency and depth coverage. It applies BES to selected layer pairs distributed across depths while keeping the remaining layers independent. Since the two streams may have different numbers of layers, the selected pairs are aligned according to their relative depths.

Let $N_{\mathrm{F}}$ and $N_{\mathrm{L}}$ denote the numbers of layers in the fine-grained and logical streams, respectively, and let $i_k^{\mathrm{F}}$ and $i_k^{\mathrm{L}}$ denote the selected layer indices for the $k$-th interaction in the two streams. Using zero-based indexing, we select every third layer of the logical expert for interaction, starting from index 2, and select the corresponding fine-grained expert layers by aligning their relative depths:
\begin{equation}
i_k^{\mathrm{L}} = 3k+2,
\quad
i_k^{\mathrm{F}} =
\left\lfloor \frac{N_{\mathrm{F}}}{N_{\mathrm{L}}}i_k^{\mathrm{L}} \right\rfloor,
\quad
k=0,\ldots,\left\lfloor \frac{N_{\mathrm{L}}}{3} \right\rfloor-1.
\label{eq:hli_layers}
\end{equation}

At each selected layer pair, BES jointly updates the states of the two streams:

\begin{equation}
(\tilde{H}_{\mathrm{F}}^{i_k^{\mathrm{F}}},\tilde{H}_{\mathrm{L}}^{i_k^{\mathrm{L}}})
=
\mathrm{BES}(H_{\mathrm{F}}^{i_k^{\mathrm{F}}},H_{\mathrm{L}}^{i_k^{\mathrm{L}}}).
\label{eq:hli_bes}
\end{equation}

All nonselected layers continue independently within their respective streams. This schedule enables information exchange at different network depths while allowing most layers in each stream to retain their own modeling capabilities, achieving a balance between interaction and efficiency.

\subsection{Progressive Evidence Training}

The two evidence streams are initialized from backbones trained for different objectives and may thus exhibit different feature distributions at the beginning of training.
Enabling interaction at full strength from the outset may lead to unstable optimization before the streams have adapted to the target task, potentially resulting in suboptimal training outcomes. Therefore, we propose Progressive Evidence Training, which gradually increases the strength of interaction between the streams, and then sequentially fine-tunes the model to strengthen its capabilities in analysis and localization.

\paragraph{Stage 1: Cross-Evidence Gated Alignment.}

At each BES layer, a scheduled bias is applied to the attention logits of bridged keys, gradually increasing cross-stream contributions while leaving native-key logits unchanged. With warm-up length $T_w$, the gate value at training step $t$ is:
\begin{equation}
\gamma(t)=
\frac{1}{2}
\left[
1-\cos\left(
\pi\cdot\min\left(1,\frac{t}{T_w}\right)
\right)
\right],
\label{eq:gate_schedule}
\end{equation}

Both streams are updated in parallel. For either direction, let $x$ denote the stream being updated and $y$ the other stream, where $(x,y)\in\{(\mathrm{F},\mathrm{L}),(\mathrm{L},\mathrm{F})\}$.
The gate introduces a bias of $\log(\epsilon+\gamma(t))$ to bridged-key logits while leaving native-key logits unchanged. The gated BES update for $x$ is:
\begin{equation}
\tilde{H}_x^n
=
\mathrm{Softmax}
\left(
\frac{Q_x^n(K_{x,+}^n)^\top}{\sqrt{d}}
+
\left[
\mathbf{0},
\log\left(\epsilon+\gamma(t)\right)\mathbf{1}
\right]
\right)
V_{x,+}^n.
\label{eq:gated_bes_attention}
\end{equation}
where $\epsilon$ is a small positive constant for numerical stability. The first block leaves native-key logits unchanged, while the second applies the scheduled bias to bridged-key logits.

The same bias is applied to the attention logits of every query. Early in training, the negative bias suppresses attention to bridged keys. As $\gamma(t)$ approaches $1$, the bias becomes approximately zero, gradually increasing cross-stream interaction while leaving native-key logits unchanged.

\paragraph{Stage 2: Capability Refinement.}

At this stage, we perform supervised fine-tuning, first for authenticity judgment and analysis, then for evidence localization, to refine both capabilities.

\paragraph{Training Objective.}

We use the following objective throughout training:
\begin{equation}
\mathcal{L}
=
\lambda_{\mathrm{txt}}\mathcal{L}_{\mathrm{txt}}
+
\lambda_{\mathrm{seg}}\mathcal{L}_{\mathrm{seg}},
\label{eq:progressive_loss}
\end{equation}
where $\mathcal{L}_{\mathrm{seg}}$ denotes the segmentation loss combining Dice and binary cross-entropy for evidence localization, and $\mathcal{L}_{\mathrm{txt}}$ the language-generation loss for authenticity analysis.

\section{Experiments}

\paragraph{Implementation Details.}
We build TRACER upon SAM \citep{kirillov2023segment} as the fine-grained evidence stream and Qwen3-VL-4B \citep{qwen3vl} as the logical evidence stream. Training runs on 8 NVIDIA RTX 4090 GPUs. Detailed experimental settings are provided in the Appendix~\ref{sec:training_details}.

\paragraph{Training Datasets.}
We train TRACER on 180K samples from CASIA v2 \citep{dong2013casia}, FantasticReality \citep{kniaz2019fantasticreality}, IMD2020 \citep{novozamsky2020imd2020}, tampered COCO \citep{lin2014coco}, tampered RAISE \citep{dangnguyen2015raise}, SynthScars train set \citep{kang2025legion}, and FakeClue \citep{wen2025fakevlm}. These datasets cover diverse forgery scenarios with localization supervision. We also use Qwen3-VL-235B \citep{qwen3vl} to generate detailed explanations for each image. Detailed training configuration and data construction are provided in the Appendix~\ref{sec:training_details}.

\paragraph{Benchmarks.}
We evaluate TRACER under three representative forgery settings: (i) traditional local manipulation on CASIAv1+ \citep{chen2021mvss}, Coverage \citep{wen2016coverage}, NIST16 \citep{guan2019mfc}, and Columbia \citep{hsu2006columbia}, (ii) generative editing, including deepfakes and AI inpainting, on OpenForensics \citep{le2021openforensics} and CocoGlide \citep{guillaro2023trufor}, (iii) full AI-generation on SynthScars test set \citep{kang2025legion}, LOKI \citep{ye2024loki}, and AGIDefect-4K \citep{sheng2026agidefect4k}, all with human-annotated anomaly regions.
We also evaluate false-positive attribution on real images from COCO 2017 \citep{lin2014coco} and SITD \citep{chen2018learning}. \textbf{\textit{These benchmarks are well-established, high-quality, and challenging, and have been widely used in prior work}} \citep{guillaro2023trufor,kang2025legion}. To assess generalization, we report results on MNW v3.0~\citep{roca2026mnw} and OpenFake~\citep{livernoche2025openfake}. They cover diverse AI-generated and AI-edited samples from recent image generators such as GPT Image 2~\citep{openai2026gptimage2}, Nano Banana 2~\citep{google2026nanobanana2}, and Qwen-Image~\citep{wu2025qwenimage}, as well as frames from video generators such as Sora 2~\citep{openai2025sora2} and Wan 2.5~\citep{alibaba2025wan25}.

\paragraph{Evaluation Metrics.}
Following prior work \citep{guillaro2023trufor}, we evaluate forgery evidence localization using mIoU measuring mask overlap, while F1 score reflects the precision\textendash{}recall balance of localized regions. We measure authenticity judgment with text accuracy (Acc), and assess the quality of anomaly analysis with the Explanation Quality Score (EQS, 0--10), assigned by Claude Sonnet 5~\citep{anthropic2026claudesonnet5} as an MLLM judge~\citep{chen2024mllmjudge}. Details of EQS are provided in Appendix Fig.~\ref{fig:supp_mllm_as_judge}, with additional MLLM and human scores in Tab.~\ref{tab:supp_eqs_cross_judge}.

\subsection{Main Results}

\paragraph{Forgery Evidence Localization.}
As shown in Tab.~\ref{tab:localization_main}, we evaluate TRACER's localization performance across three representative forgery scenarios: traditional local manipulation, generative editing, and full AI-generation. Existing methods emphasize specific evidence, such as frequency artifacts or semantic anomalies, making it difficult to generalize their localization capabilities across diverse forms of forgery. TRACER addresses this limitation by integrating fine-grained and logical evidence to capture distributional discrepancies between forged and real images, enabling anomaly localization across diverse forgery scenarios. It improves average mIoU and F1 by 8.5\% and 11.2\% over TruFor \citep{guillaro2023trufor}, which exploits noise inconsistencies, and also outperforms SIDA \citep{huang2024sida}, which models semantic anomalies. Notably, CocoGlide \citep{guillaro2023trufor} is a challenging benchmark for generative editing, where manipulated regions blend naturally into their surroundings, obscuring manipulation boundaries. TRACER's substantial gains suggest that dual-evidence modeling helps localize these difficult-to-distinguish, well-blended forgeries.

\begingroup
\setlength{\intextsep}{4pt}
\vspace{-4pt}
\begin{table}[H]
\setlength{\belowcaptionskip}{8pt}
\caption{Comparison of forgery evidence localization across three representative forgery scenarios using mIoU and F1 as evaluation metrics. \textbf{Bold} indicates the best performance, and \underline{underlined} denotes the second-best. \textbf{For fair comparison, baselines are all trained on the same training data as our method, ensuring a consistent training data setting across all methods.}}
\label{tab:localization_main}
\centering
\fontsize{8pt}{9pt}\selectfont
\setlength{\tabcolsep}{0.8pt}
\renewcommand{\arraystretch}{1.2}
\resizebox{\textwidth}{!}{
\begin{tabular}{lcccccccccccccccccc}
\toprule
\multirow{2}{*}{\raisebox{-3.0ex}{{\fontsize{8pt}{9pt}\selectfont Method}}}
& \multicolumn{6}{c}{{\fontsize{8pt}{9pt}\selectfont Trad. Local Manipulation}}
& \multicolumn{4}{c}{{\fontsize{8pt}{9pt}\selectfont Generative Edit}}
& \multicolumn{6}{c}{{\fontsize{8pt}{9pt}\selectfont Fully AI-generated}}
& \multicolumn{2}{c}{\multirow{2}{*}{\raisebox{-0.7ex}{{\fontsize{8pt}{9pt}\selectfont AVE}}}} \\
\cmidrule(lr){2-7}
\cmidrule(lr){8-11}
\cmidrule(lr){12-17}
& \multicolumn{2}{c}{CASIAv1+}
& \multicolumn{2}{c}{Coverage}
& \multicolumn{2}{c}{NIST16}
& \multicolumn{2}{c}{OpenFor.}
& \multicolumn{2}{c}{CocoGlide}
& \multicolumn{2}{c}{SynthScars}
& \multicolumn{2}{c}{LOKI}
& \multicolumn{2}{c}{AGIDefect}
& \multicolumn{2}{c}{} \\
& mIoU & F1 & mIoU & F1 & mIoU & F1 & mIoU & F1 & mIoU & F1 & mIoU & F1 & mIoU & F1 & mIoU & F1 & mIoU & F1 \\
\midrule
MVSS-Net \citep{chen2021mvss} & .695 & .503 & .583 & .404 & .526 & .176 & .788 & .791 & .544 & .468 & \underline{.547} & \underline{.324} & .440 & .284 & .519 & .162 & .580 & .389 \\
DetectiveSAM \citep{lek2026detectivesam} & .608 & .372 & .511 & .266 & .476 & .124 & .552 & .373 & .521 & .485 & .494 & .149 & .435 & .262 & .499 & .096 & .512 & .266 \\
TruFor \citep{guillaro2023trufor} & .753 & .685 & \underline{.626} & \underline{.513} & .509 & .290 & \textbf{.829} & \underline{.827} & .512 & .475 & .538 & .314 & .442 & \textbf{.304} & .516 & .196 & \underline{.591} & \underline{.451} \\
CAT-Net v2\citep{kwon2021catnet} & .753 & .718 & .606 & .470 & .523 & .287 & .746 & .641 & \underline{.610} & .502 & .518 & .210 & \textbf{.447} & .284 & .498 & .098 & .588 & .401 \\
SAFIRE\citep{kwon2025safire} & .471 & .315 & .441 & .401 & .531 & \underline{.440} & .431 & .243 & .436 & .478 & .422 & .217 & .407 & .204 & .332 & .113 & .434 & .301 \\
Mesorch\citep{zhu2024mesorch} & \underline{.853} & \underline{.821} & .614 & .479 & .546 & .208 & .774 & .785 & .518 & .476 & .503 & .257 & .397 & .234 & .511 & .138 & .590 & .425 \\
LISA(7B)\citep{lai2023lisa} & .721 & .534 & .507 & .307 & \underline{.559} & .268 & .705 & .622 & .530 & .500 & .524 & .273 & .436 & .269 & .525 & .188 & .563 & .370 \\
FakeShield(22B)\citep{xu2024fakeshield} & .724 & .520 & .476 & .233 & .548 & .292 & .633 & .485 & .543 & \underline{.506} & .377 & .189 & \underline{.444} & .268 & .518 & .157 & .533 & .331 \\
LEGION(8B)\citep{kang2025legion} & .653 & .439 & .464 & .217 & .527 & .257 & .629 & .443 & .534 & .481 & .525 & .226 & .440 & .284 & .516 & .175 & .536 & .315 \\
SIDA(13B)\citep{huang2024sida} & .693 & .511 & .492 & .268 & .537 & .213 & .679 & .591 & .554 & .503 & .534 & .278 & .443 & .285 & \underline{.532} & \underline{.207} & .558 & .357 \\
\rowcolor{rowblue}
\textbf{TRACER(5B)} & \textbf{.916} & \textbf{.893} & \textbf{.832} & \textbf{.781} & \textbf{.638} & \textbf{.458} & \underline{.812} & \textbf{.832} & \textbf{.668} & \textbf{.641} & \textbf{.560} & \textbf{.359} & .437 & \underline{.292} & \textbf{.547} & \textbf{.246} & \textbf{.676} & \textbf{.563} \\
\specialrule{\heavyrulewidth}{0pt}{\belowbottomsep}
\end{tabular}
}
\end{table}
\endgroup

\paragraph{Authenticity Judgment and Analysis.}
Tab.~\ref{lab:language-extra-level} compares TRACER with closed-source multimodal models such as GPT-5.5 \citep{openai2026gpt55} and open-source models specialized in forgery detection, such as SIDA \citep{huang2024sida}, on image authenticity judgment and anomaly analysis. Many baselines exhibit an imbalanced tendency to favor real-image predictions over forgery detection, resulting in high acceptance of real images but poor recognition of forgeries. In contrast, TRACER's dual-evidence modeling enables precise capture of anomalies in forged images, supporting accurate detection across diverse forgery types, fewer false positives on real images, and detailed explanations of its authenticity judgments. It achieves highly competitive Acc on forged images, outperforming most existing models. Moreover, TRACER achieves the highest balanced accuracy, surpassing Gemini 3.1 Pro \citep{google2026gemini31pro} by 21.7\%, and obtains the excellent EQS, indicating the strongest analysis capability in explaining forgery-related visual inconsistencies. Additional MLLM and human scores are reported in Appendix Tab.~\ref{tab:supp_eqs_cross_judge}.

\begingroup
\setlength{\intextsep}{4pt}
\begin{table}[H]
\setlength{\belowcaptionskip}{8pt}
\caption{Comparison of authenticity judgment and analysis across three forgery scenarios and real images using Acc and EQS. All results are averaged over three independent evaluation runs. \textbf{-} indicates that a model does not support the corresponding capability.}
\label{lab:language-extra-level}
\centering
\fontsize{7.4pt}{9pt}\selectfont
\setlength{\tabcolsep}{0.8pt}
\renewcommand{\arraystretch}{1.2}
\begin{tabular*}{\linewidth}{lcccccccccccccccc@{}}
\toprule
\multirow{3}{*}{Method}
& \multicolumn{4}{c}{Trad. Local Manipulation}
& \multicolumn{4}{c}{Generative Edit}
& \multicolumn{4}{c}{Fully AI-generated}
& \multicolumn{4}{c}{Real} \\
\cmidrule(lr){2-5}
\cmidrule(lr){6-9}
\cmidrule(lr){10-13}
\cmidrule(lr){14-17}
& \multicolumn{2}{c}{CASIAv1+}
& \multicolumn{2}{c}{Columbia}
& \multicolumn{2}{c}{OpenFor.}
& \multicolumn{2}{c}{CocoGlide}
& \multicolumn{2}{c}{SynthScars}
& \multicolumn{2}{c}{LOKI}
& \multicolumn{2}{c}{COCO}
& \multicolumn{2}{c}{SITD} \\
& Acc & EQS & Acc & EQS & Acc & EQS & Acc & EQS & Acc & EQS & Acc & EQS & Acc & EQS & Acc & EQS \\
\midrule
GPT-5.5 \citep{openai2026gpt55} & .182 & 8.13 & .789 & \underline{8.82} & .055 & 5.46 & .006 & 5.39 & .865 & \underline{8.39} & .695 & 6.38 & .843 & 7.46 & .911 & 8.03 \\
Gemini 3.1 Pro \citep{google2026gemini31pro} & .610 & \underline{8.78} & \underline{.902} & 8.17 & .116 & 5.92 & .019 & 4.76 & .879 & 7.07 & .794 & 7.63 & .862 & 8.27 & .900 & \underline{8.12} \\
Qwen3.7 Max \citep{alibaba2026qwen37max} & .187 & 4.67 & .839 & 8.01 & .024 & \underline{6.79} & .005 & 5.96 & .815 & 5.51 & .670 & \textbf{8.96} & .713 & \underline{8.34} & \underline{.967} & 7.81 \\
FakeShield(22B) \citep{xu2024fakeshield} & \underline{.801} & 7.31 & .448 & 7.09 & \underline{.897} & 3.04 & \textbf{.843} & \underline{8.23} & - & - & .703 & - & .407 & 5.04 & .944 & 6.77 \\
FakeVLM(7B) \citep{wen2025fakevlm} & - & - & - & - & .275 & 2.83 & .027 & 3.54 & \underline{.934} & 4.89 & \underline{.893} & 4.65 & \textbf{.884} & 6.58 & .144 & 6.90 \\
SIDA(13B) \citep{huang2024sida} & .316 & 6.45 & .655 & 5.46 & .022 & 4.74 & .553 & 2.99 & .182 & 3.75 & .127 & 2.04 & .748 & 3.76 & .833 & 5.04 \\
\rowcolor{rowblue}
\textbf{TRACER(5B)} & \textbf{.886} & \textbf{8.98} & \textbf{1.00} & \textbf{9.14} & \textbf{.999} & \textbf{8.69} & \underline{.820} & \textbf{8.61} & \textbf{.999} & \textbf{8.45} & \textbf{.961} & \underline{8.50} & \underline{.872} & \textbf{8.78} & \textbf{.978} & \textbf{8.39} \\
\specialrule{\heavyrulewidth}{0pt}{\belowbottomsep}
\end{tabular*}
\end{table}
\endgroup

\paragraph{Zero-Shot Generalization to Recent Generators.}

\setlength{\intextsep}{0pt}

\begin{wraptable}{r}{0.5\textwidth}
\vspace{-0pt}
\setlength{\abovecaptionskip}{0pt}
\setlength{\belowcaptionskip}{3pt}
\caption{Comparison of zero-shot authenticity judgment using Acc to assess model generalization across images and videos generated by unseen image and video generators.}
\label{lab:aigc-generation-extra-level}
\centering
\begingroup
\fontsize{5pt}{7.8pt}\selectfont
\setlength{\tabcolsep}{0.5pt}
\renewcommand{\arraystretch}{0.94}
\resizebox{\linewidth}{!}{%
\begin{tabular}{lcccccc}
\specialrule{\heavyrulewidth}{\abovetopsep}{1pt}
\multirow[c]{3}{*}[-5pt]{Method}
& \multicolumn{3}{c}{Image}
& \multicolumn{2}{c}{Video}
& \multirow[c]{3}{*}[-0.5pt]{AVE} \\[-2pt]
\cmidrule(lr){2-4} \cmidrule(lr){5-6}
\noalign{\vskip -1.2pt}
& \makecell{GPT\\[-3pt]Image\\[-3pt]2}
& \makecell{Nano\\[-3pt]Banana\\[-3pt]2}
& \makecell{Qwen\\[-2.5pt]Image}
& \makecell{Sora\\[-2.5pt]2}
& \makecell{Wan\\[-2.5pt]2.5}
& \\[-1.5pt]
& Acc & Acc & Acc & Acc & Acc & Acc \\[-1pt]
\midrule
CNNSpot~\citep{wang2020cnnspot}
& .443 & .439 & .444 & .000 & .000 & .265 \\
UnivFD~\citep{ojha2023universal}
& .478 & .470 & .473 & .108 & .045 & .315 \\
AIDE~\citep{yan2024aide}
& \underline{.915} & .478 & .515 & .072 & .127 & .421 \\
Aligned~\citep{rajan2024aligned}
& .504 & .632 & .640 & .041 & .008 & .365 \\
DRCT~\citep{chen2024drct}
& .495 & .648 & .591 & .266 & .536 & .507 \\
SPAI~\citep{karageorgiou2025spai}
& .720 & .605 & .695 & .386 & .443 & .570 \\
CO-SPY~\citep{cheng2025cospy}
& .419 & .421 & .602 & .488 & .528 & .492 \\
GAPL~\citep{qin2025gapl}
& .796 & .556 & .739 & .585 & .761 & .687 \\
DDA~\citep{chen2025dda}
& .738 & .612 & .805 & .505 & .911 & .714 \\
SICA~\citep{du2026sica}
& .354 & .269 & .404 & .418 & .137 & .316 \\
SIDA(13B)~\citep{huang2024sida}
& .447 & .522 & .508 & .438 & .597 & .502 \\
FakeVLM(7B)~\citep{wen2025fakevlm}
& .879 & \underline{.937} & \underline{.921}
& \underline{.804} & \underline{.960} & \underline{.900} \\
\rowcolor{rowblue}
\textbf{TRACER(5B)}
& \textbf{.943} & \textbf{.976} & \textbf{.947}
& \textbf{.835} & \textbf{.977} & \textbf{.936} \\
\specialrule{\heavyrulewidth}{0pt}{\belowbottomsep}
\end{tabular}%
}
\endgroup
\end{wraptable}

We evaluate TRACER's out-of-domain (OOD) generalization on MNW v3.0~\citep{roca2026mnw} and OpenFake~\citep{livernoche2025openfake}, which cover diverse image and video forgeries from recent generators, including hybrid manipulations. Neither TRACER nor the baselines are trained on this dataset, and the highly realistic samples further challenge their ability to capture diverse subtle anomalies. As shown in Tab.~\ref{lab:aigc-generation-extra-level}, TRACER achieves the highest average accuracy in authenticity judgment and reaches 94.3\% on images generated by GPT Image 2~\citep{openai2026gptimage2}, an absolute gain of 6.4\% over FakeVLM~\citep{wen2025fakevlm}, a method that primarily captures semantic cues. By focusing on deviations from real-image distributions rather than generator-specific artifacts, TRACER demonstrates strong generalization across unseen generators and diverse forgery forms.
Moreover, we report OOD results for evidence localization capability in Tab.~\ref{tab:supp_zero_shot_localization}.

\subsection{Ablation Studies}

\paragraph{\textcolor{black}{Dual Streams and Bidirectional Evidence Sharing.}}

As shown in Tab.~\ref{lab:sam-vlm-setting}, we evaluate the effectiveness of TRACER's dual-evidence modeling and bidirectional interaction. The single-stream variants underperform the dual-stream model, showing that neither evidence type alone is sufficient and that their interaction is important for diverse forgeries.
Removing fine-grained$\to$logical sharing causes a larger drop in authenticity judgment, particularly for local edits, whereas removing logical$\to$fine-grained sharing mainly degrades localization, especially for fully synthetic images.
With both directions enabled, BES achieves the highest average localization and judgment scores among the variants, supporting the benefit of bidirectional evidence interaction.

\begin{figure}[H]
    \centering
    \includegraphics[width=1\linewidth]{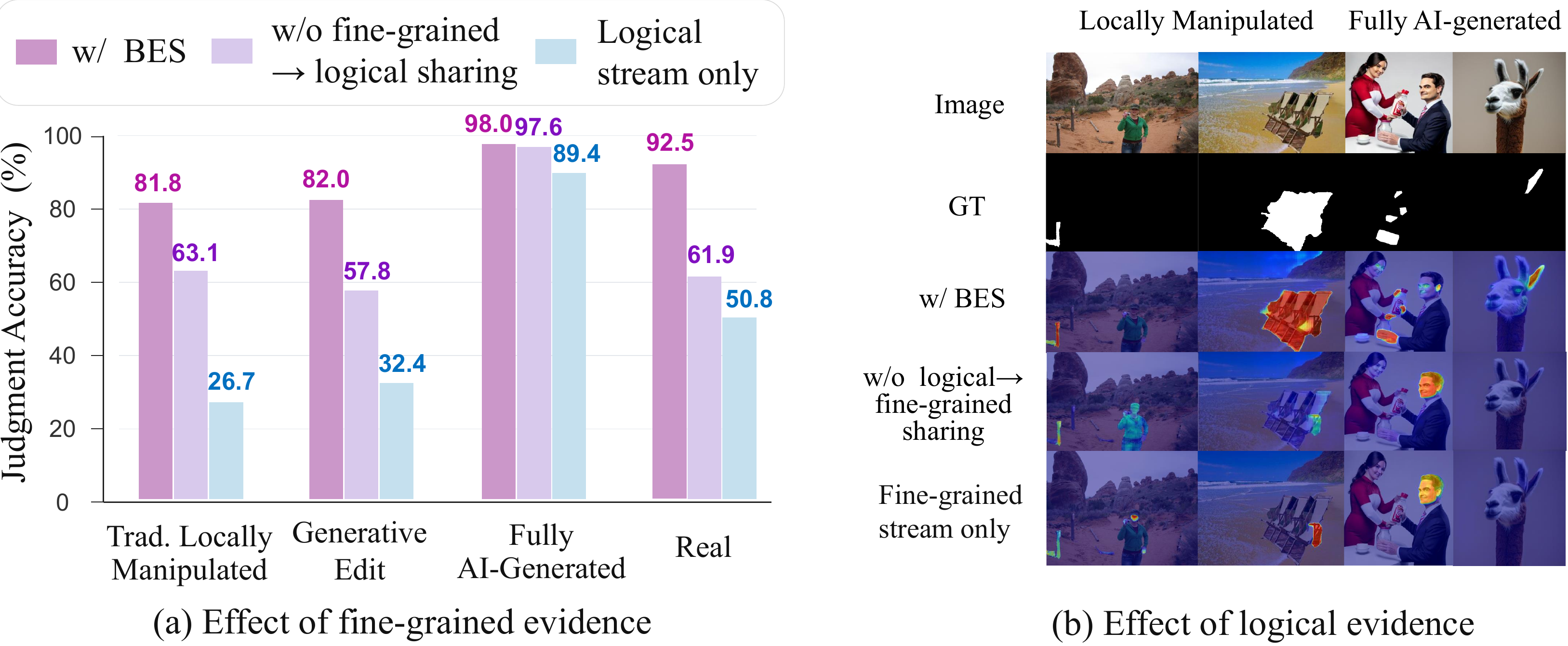}
    \setlength{\abovecaptionskip}{0pt}
    \vspace{-8pt}
    \caption{Effect of fine-grained evidence and logical evidence on authenticity judgment and localization for different forgery scenarios.}
    \label{fig:mask}
    \vspace{-4pt}

\end{figure}

Qualitative results further clarify the respective roles of the two evidence views. In Fig.~\ref{fig:mask} (a), the logical stream variant shows the weakest separation between local edits and real images, while disabling fine-grained$\to$logical sharing also noticeably reduces this separation. This indicates that localized forensic cues from the fine-grained stream help identify subtle anomalies and reduce false alarms.
In Fig.~\ref{fig:mask} (b), both the fine-grained stream variant and removing logical$\to$fine-grained sharing degrade the localization of semantic- and object-related anomalies, leading to missed evidence and spurious regions. This suggests that semantic context from the logical stream guides evidence localization. For example, in the first case, recognizing that two identical sticks violate the expected image content helps the model focus on the manipulated stick. Together, these results show the distinct roles of the two sharing directions.

\begin{table}[H]
\setlength{\belowcaptionskip}{6pt}
\caption{Ablation study of dual-evidence modeling and BES, validating the effectiveness of joint modeling and bidirectional interaction between fine-grained and logical evidence. Each single-stream variant supports only its corresponding function.}
\label{lab:sam-vlm-setting}
\centering
\begingroup
\fontsize{6.5pt}{7.2pt}\selectfont
\setlength{\tabcolsep}{3.0pt}
\renewcommand{\arraystretch}{1.1}
\resizebox{1\textwidth}{!}{
\begin{tabular}{lcccccccccccc}
\toprule
\multirow{3}{*}{Setting}
& \multicolumn{4}{c}{Trad. Local Manipulation}
& \multicolumn{2}{c}{Gen. Edit}
& \multicolumn{4}{c}{Fully AI-generated}
& \multicolumn{2}{c}{\multirow{2.5}{*}{AVE}} \\
\cmidrule(lr){2-5}
\cmidrule(lr){6-7}
\cmidrule(lr){8-11}
\noalign{\vskip -1.5pt}
& \multicolumn{2}{c}{CASIAv1+}
& \multicolumn{2}{c}{Coverage}
& \multicolumn{2}{c}{CocoGlide}
& \multicolumn{2}{c}{SynthScars}
& \multicolumn{2}{c}{LOKI}
& \multicolumn{2}{c}{} \\[0.5pt]
& mIoU & Acc & mIoU & Acc & mIoU & Acc & mIoU & Acc & mIoU & Acc & mIoU & Acc \\
\midrule
\multicolumn{13}{l}{\tiny\textbf{\textit{Single Evidence Stream}}} \\
fine-grained stream only
& .882 & - & .757 & - & .643 & - & .481 & - & .419 & - & .636 & - \\
logical stream only
& - & .393 & - & .140 & - & .324 & - & .971 & - & .817 & - & .529 \\
\specialrule{0.4pt}{1pt}{1pt}
\multicolumn{13}{l}{\tiny\textbf{\textit{Dual Evidence Stream}}} \\
\makecell[l]{w/o fine-grained$\to$logical sharing}
& \underline{.912} & .652 & \underline{.829} & .610
& \underline{.646} & .578 & \textbf{.562} & \underline{.992}
& \underline{.435} & \underline{.960} & \underline{.677} & .758 \\
\makecell[l]{w/o logical$\to$fine-grained sharing}
& .910 & \underline{.879} & .825 & \underline{.700}
& .641 & \underline{.674} & .474 & \textbf{.999}
& .420 & .929 & .654 & \underline{.836} \\
\rowcolor{rowblue}
w/ BES
& \textbf{.916} & \textbf{.886} & \textbf{.832} & \textbf{.750}
& \textbf{.668} & \textbf{.820} & \underline{.560} & \textbf{.999}
& \textbf{.437} & \textbf{.961} & \textbf{.683} & \textbf{.883} \\
\specialrule{\heavyrulewidth}{0pt}{\belowbottomsep}
\end{tabular}
}
\endgroup

\end{table}

\begingroup
\color{black}
\hypersetup{allcolors=black,linkcolor=blue}
\setlength{\columnsep}{4pt}
\setlength{\intextsep}{6pt}

\paragraph{Different Fusion Strategies.}

\begin{wraptable}{r}{0.43\textwidth}
\vspace{-\intextsep}
\centering
\begingroup
\setlength{\abovecaptionskip}{0pt}
\setlength{\belowcaptionskip}{4pt}
\caption{Ablation of fusion strategies.}
\label{tab:fusion_ablation}
\fontsize{6.5pt}{7.2pt}\selectfont
\setlength{\tabcolsep}{0.6pt}
\renewcommand{\arraystretch}{1.30}
\setlength{\extrarowheight}{1pt}
\arrayrulecolor{black}
\resizebox{1.0\linewidth}{!}{
\begin{tabular}{@{}l<{\hspace{3pt}}*{7}{c}@{}}
\toprule
\multirow{2}{*}{Setting}
& \multicolumn{2}{c}{CASIAv1+}
& \multicolumn{2}{c}{CocoGlide}
& \multicolumn{2}{c}{SynthScars}
& SITD \\
\cmidrule(lr){2-3}
\cmidrule(lr){4-5}
\cmidrule(lr){6-7}
\cmidrule(lr){8-8}
& mIoU & Acc & mIoU & Acc & mIoU & Acc & Acc \\
\midrule
\makecell[l]{Final-layer\\Feature Fusion} & .848 & .826 & \underline{.605} & .691 & .476 & .898 & .948 \\
\addlinespace[1.5pt]
\makecell[l]{Layer-wise\\Feature Fusion} & \underline{.880} & \underline{.841} & \underline{.605} & \underline{.727} & \underline{.550} & \underline{.954} & \underline{.950} \\
\addlinespace[1.5pt]
\makecell[l]{Layer-wise\\Cross-Attn} & .590 & .460 & .485 & .428 & .471 & .260 & .922 \\
\rowcolor{rowblue}
\parbox[c][17pt][c]{1.3cm}{\raggedright\textbf{Layer-wise}\\\textbf{BES}} & \textbf{.916} & \textbf{.886} & \textbf{.668} & \textbf{.820} & \textbf{.560} & \textbf{.999} & \textbf{.978} \\
\specialrule{\heavyrulewidth}{0pt}{\belowbottomsep}
\end{tabular}
}
\arrayrulecolor{black}
\endgroup
\vspace{-3pt}
\end{wraptable}

To assess how fusion strategies affect performance, we compare BES with three baselines using the same dual-stream backbones and training procedure, as shown in Tab.~\ref{tab:fusion_ablation}. Final-layer Feature Fusion concatenates each stream's final features with MLP-projected features from the other stream. Layer-wise Feature Fusion extends feature concatenation to multiple depths following our hybrid layer interaction schedule. Layer-wise Cross-Attn uses each stream's $Q$ to attend exclusively to the other stream's $K/V$, without incorporating its own $K/V$.
As shown in Tab.~\ref{tab:fusion_ablation}, Layer-wise BES performs best. Layer-wise Feature Fusion performs worse, possibly because simple concatenation does not fully capture the relationships between the two evidence views. Its advantage over Final-layer Feature Fusion suggests better evidence use through interaction across depths. Layer-wise Cross-Attn degrades substantially, possibly because cross-stream inputs overwhelm native evidence and disrupt each expert's analysis. These results support BES in promoting collaboration between the two streams.

\par
\endgroup

\paragraph{Hybrid Layer Interaction.}
Tab.~\ref{lab:inter-layer-ablation} compares interaction schedules with different densities and depth distributions. Dense interaction increases latency without improving performance, whereas sparse interaction reduces both localization and judgment scores. Among schedules with the same number of interaction layers, distributing them across multiple depths yields higher scores than concentrating them at a single early, middle, or late stage. Under the evaluated settings, the hybrid schedule offers the most favorable performance-latency trade-off.

\begin{table}[H]
\centering

\begin{minipage}[H]{0.49\linewidth}
\vspace{0pt}
\setlength{\belowcaptionskip}{6pt}
\captionof{table}{
Ablation study of Hybrid Layer Interaction with varying interaction
densities and depth distributions. \#Int. denotes the number of active cross-stream interaction layers, and latency denotes
inference time in seconds.
}
\label{lab:inter-layer-ablation}

\centering
\begingroup
\fontsize{6.2pt}{7pt}\selectfont
\setlength{\heavyrulewidth}{0.1em}
\setlength{\lightrulewidth}{0.06em}
\setlength{\cmidrulewidth}{0.06em}
\setlength{\tabcolsep}{3.6pt}
\renewcommand{\arraystretch}{1.0}

\resizebox{\linewidth}{!}{%
\begin{tabular}{ccccccc}
\toprule
\multirow[c]{2}{*}{Layer Sel.}
& \multirow[c]{2}{*}{\#Int.}
& \multicolumn{2}{c}{CASIAv1+}
& \multicolumn{2}{c}{SynthScars}
& \multirow[c]{2}{*}{Latency} \\[-1.2pt]

\cmidrule(lr){3-4}
\cmidrule(lr){5-6}
\noalign{\vskip -0.8pt}

& & mIoU & Acc & mIoU & Acc & \\[-0.8pt]
\midrule

\multicolumn{7}{l}{\bfseries\itshape Interaction Density} \\
Sparse & 4
& .912 & .872 & .492 & .789 & 10.04 \\
Dense & 32
& .627 & .681 & .487 & .992 & 15.47 \\

\midrule
\addlinespace[1pt]

\multicolumn{7}{l}{\bfseries\itshape Interaction Depth} \\
Early & 12
& .578 & .650 & .490 & .994 & 10.73 \\
Middle & 12
& .907 & .814 & .547 & .989 & 10.73 \\
Late & 12
& .505 & .124 & .461 & .067 & 10.73 \\

\rowcolor{rowblue}
Hybrid & 12
& \textbf{.916}
& \textbf{.886}
& \textbf{.560}
& \textbf{.999}
& 10.73 \\
\specialrule{\heavyrulewidth}{0pt}{\belowbottomsep}
\end{tabular}%
}

\endgroup
\end{minipage}
\hfill
\begin{minipage}[H]{0.49\linewidth}
\vspace{0pt}
\setlength{\belowcaptionskip}{6pt}
\captionof{table}{
Ablation study of the Progressive Evidence Training. Train denotes
whether Stage 1 is performed, while Gate controls whether Stage 1 uses
scheduled gating instead of direct training. Stage 2 corresponds to
subsequent refinement.
}
\label{lab:stage-gating-ablation}

\centering
\begingroup
\fontsize{6.2pt}{7pt}\selectfont
\setlength{\heavyrulewidth}{0.1em}
\setlength{\lightrulewidth}{0.06em}
\setlength{\cmidrulewidth}{0.06em}
\setlength{\tabcolsep}{3.6pt}

\renewcommand{\arraystretch}{1.5}

\resizebox{\linewidth}{!}{%
\begin{tabular}{ccccccc}
\toprule
\multicolumn{2}{c}{Stage 1}
& \multirow[c]{2}{*}{Stage 2}
& \multicolumn{2}{c}{CASIAv1+}
& \multicolumn{2}{c}{SynthScars} \\

\cmidrule(lr){1-2}
\cmidrule(lr){4-5}
\cmidrule(lr){6-7}

Train & Gate & & mIoU & Acc & mIoU & Acc \\
\midrule
\ding{51} & \ding{55} & \ding{55}
& .903 & .561 & .534 & .938 \\

\ding{51} & \ding{51} & \ding{55}
& .912 & .839 & .557 & .982 \\

\ding{55} & \ding{55} & \ding{51}
& .854 & .497 & .491 & .924 \\

\rowcolor{rowblue}
\ding{51} & \ding{51} & \ding{51}
& \textbf{.916}
& \textbf{.886}
& \textbf{.560}
& \textbf{.999} \\
\specialrule{\heavyrulewidth}{0pt}{\belowbottomsep}
\end{tabular}%
}

\endgroup
\end{minipage}

\end{table}

\paragraph{Progressive Evidence Training.}
Comparing the first two rows of Tab.~\ref{lab:stage-gating-ablation}, the scheduled gate yields higher localization and analysis scores than directly enabling cross-stream interaction. Training with Stage 2 alone results in lower performance, suggesting that Stage 1 provides a useful initialization before capability refinement. Combining the scheduled Stage 1 with Stage 2 obtains the best results among the evaluated training configurations.

\begingroup
\color{black}
\hypersetup{allcolors=black,linkcolor=blue,citecolor=blue}
\subsection{Visualization}
\label{sec:expert_visualization}
\paragraph{Dual-Stream Spatial Focus.}
To compare the spatial focus of the Fine-Grained and Logical Experts, we extract intermediate-layer features from both streams during the forward pass. Following LayerCAM \citep{jiang2021layercam}, we weight these feature activations by their positive gradients to obtain response maps.  Let $\Omega$ denote the locations with the highest 10\% of forgery scores in the final segmentation output. We define $S$ as the mean difference between forged and non-forged logits over $\Omega$, reflecting the model's preference for a forged prediction. We then use backpropagation to compute the gradients of $S$ with respect to the intermediate features $A$ of each stream:
\begin{align}
S &= \frac{1}{|\Omega|}\sum_{p\in\Omega}
\left(z_{\mathrm{fg}}(p)-z_{\mathrm{bg}}(p)\right),
\label{eq:localization_score} \\
H(i,j) &= \operatorname{ReLU}\!\left(
\sum_c A(i,j,c)\operatorname{ReLU}\!\left(
\frac{\partial S}{\partial A(i,j,c)}
\right)\right).
\label{eq:expert_response}
\end{align}
Here, $z_{\mathrm{fg}}(p)$ and $z_{\mathrm{bg}}(p)$ are the forged and non-forged logits at output location $p$, $H(i,j)$ is the response at feature-map location $(i,j)$, and $c$ indexes channels. Each map is resized to the input resolution, independently normalized, and overlaid on the image with identical rendering settings for both streams.

As shown in Fig.~\ref{fig:expert_response_visualization}, the two experts show distinct responses to the same localization score: the Fine-Grained Expert responds strongly along the deer's boundary and antlers, while the Logical Expert shows broader responses over object regions, including the deer and the person. These spatial differences align with the intended roles of the two streams, supporting our dual-stream design for joint fine-grained and logical evidence modeling.
\par

\begin{figure}[!t]
    \color{black}
    \hypersetup{allcolors=black}
    \centering
    \includegraphics[width=1.0\textwidth]{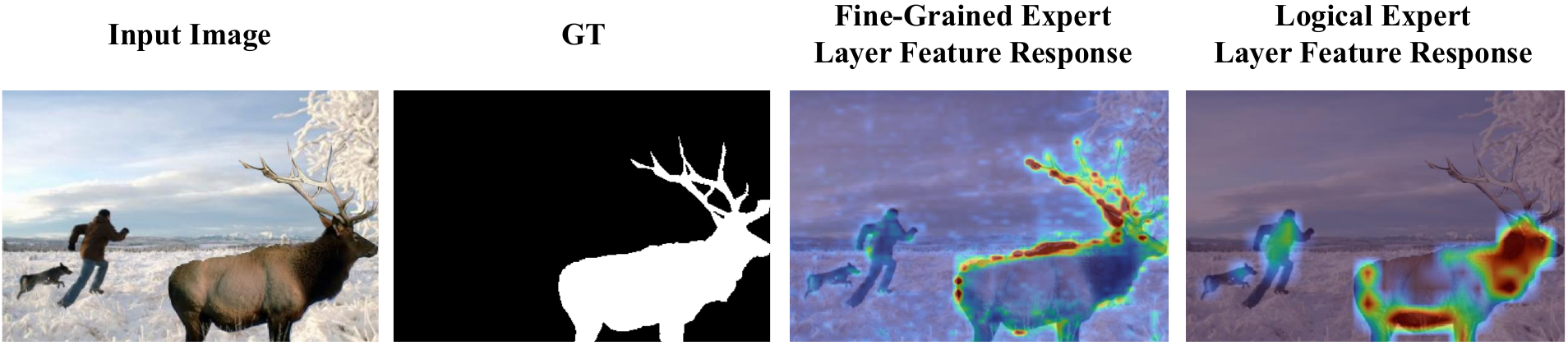}
    \setlength{\abovecaptionskip}{2pt}
    \caption{Gradient-weighted response maps generated from the intermediate-layer features of the two experts during authenticity assessment. Each map is independently normalized, with warmer colors indicating stronger positive responses.}
    \label{fig:expert_response_visualization}
\end{figure}

\paragraph{Qualitative Results.}

As shown in Fig.~\ref{fig:qualitative_results}, TRACER localizes anomalous regions and provides detailed explanations across diverse forgery types, including copy-move, inpainting, face swapping, and full-image generation. In the mixed-forgery example, TRACER localizes all three manipulated regions and explains the visual artifacts in each. For the real photograph, it predicts an empty mask and explains why the unusual placement of the banana is physically plausible. These examples demonstrate TRACER’s strong forgery localization and explanation capabilities.

\par

\begin{figure}[!t]
    \color{black}
    \hypersetup{allcolors=black}
    \centering
    \includegraphics[width=1.0\textwidth]{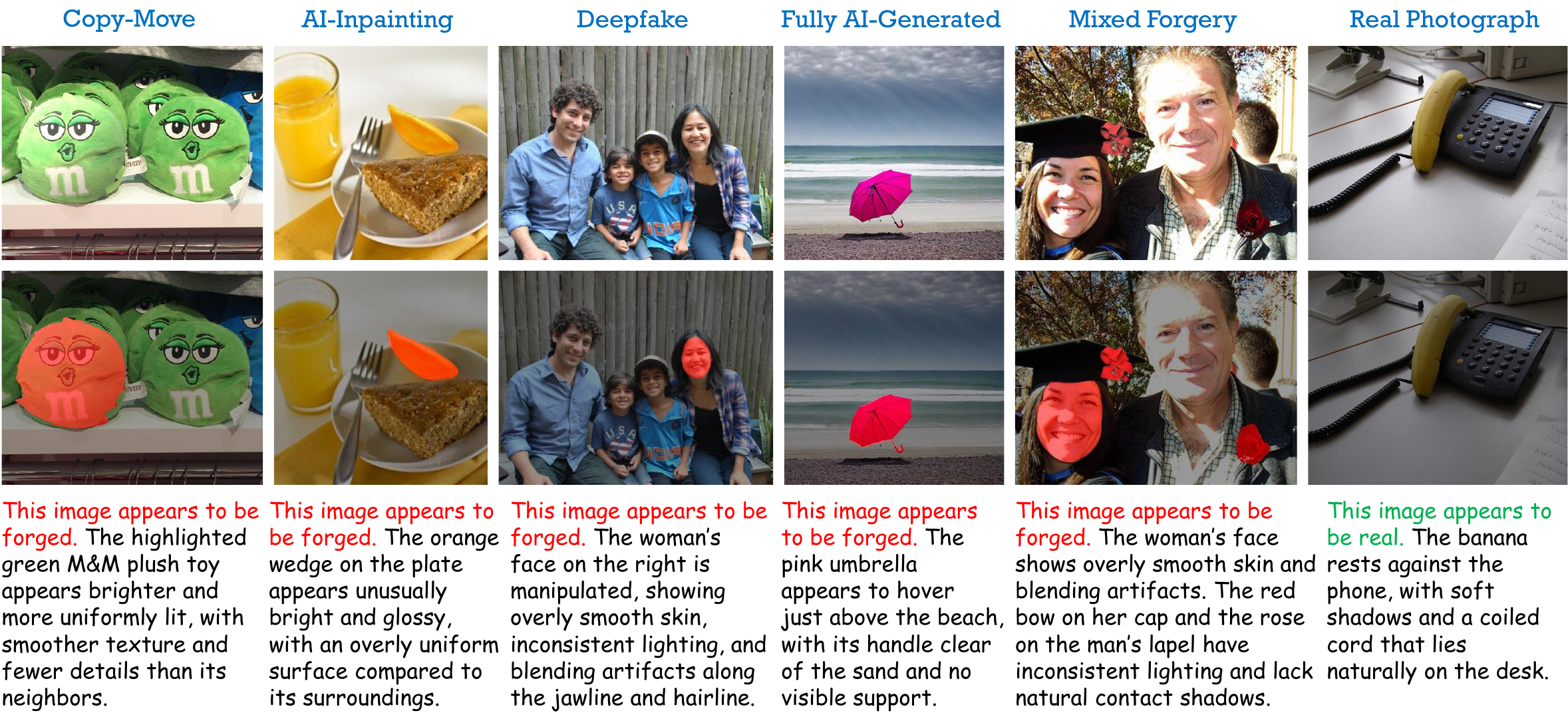}
    \setlength{\abovecaptionskip}{2pt}
    \caption{Qualitative results for forgery evidence localization and analysis. TRACER localizes anomalous regions and explains their visual artifacts across diverse forgery types, even when multiple manipulation techniques are combined in a single image.}
    \label{fig:qualitative_results}
\end{figure}
\FloatBarrier
\endgroup

\section{Conclusion}

In this work, we propose Image Forgery Evidence Localization and Analysis as a new task. To address it, we introduce TRACER, a dual-stream framework that jointly captures fine-grained and logical anomaly evidence in forged images to enable generalizable detection across diverse forgery forms. Bidirectional Evidence Sharing and Hybrid Layer Interaction enable information exchange at selected feature levels, while Progressive Evidence Training gradually strengthens cross-stream interaction. Experiments across diverse forgery scenarios demonstrate state-of-the-art performance and strong zero-shot generalization.
These results highlight TRACER's potential to generalize to emerging forgery techniques. We believe that evidence-centered modeling may enable more reliable and interpretable detection, safeguarding visual authenticity and trust in digital media.

\bibliographystyle{tracer}
\bibliography{references}

\clearpage
\setlength{\intextsep}{12pt plus 2pt minus 2pt}
\setcounter{secnumdepth}{3}
\appendix
\section{Appendix}
\label{sec:appendix}

\subsection{Training Details}
\label{sec:training_details}

\subsubsection{Data Construction Pipeline}
\label{app:data_construction}

Each training sample consists of an input image, a localization mask for anomaly evidence regions, and an evidence-grounded textual analysis supporting the authenticity judgment. This common format provides unified supervision across the training set. The complete dataset will be made publicly available.

\paragraph{Step 1: Collect and standardize the data.}
We collect samples from CASIAv2 \citep{dong2013casia}, FantasticReality \citep{kniaz2019fantasticreality}, IMD2020 \citep{novozamsky2020imd2020}, tampered COCO \citep{lin2014coco}, tampered RAISE \citep{dangnguyen2015raise}, and the SynthScars training split \citep{kang2025legion}. Together, these datasets cover real images and diverse forgery scenarios, including traditional local manipulation, generative editing, and fully AI-generated images. Across these datasets, the annotations include masks for locally manipulated regions and human-annotated masks for structural or logical artifacts in fully AI-generated images, which serve as supervision for anomaly localization. To maintain a balanced data distribution, we use equal numbers of real and forged images and keep the sample counts across different forgery types approximately balanced.

\begin{figure}[!htbp]
    \centering
    \includegraphics[width=0.98\textwidth]{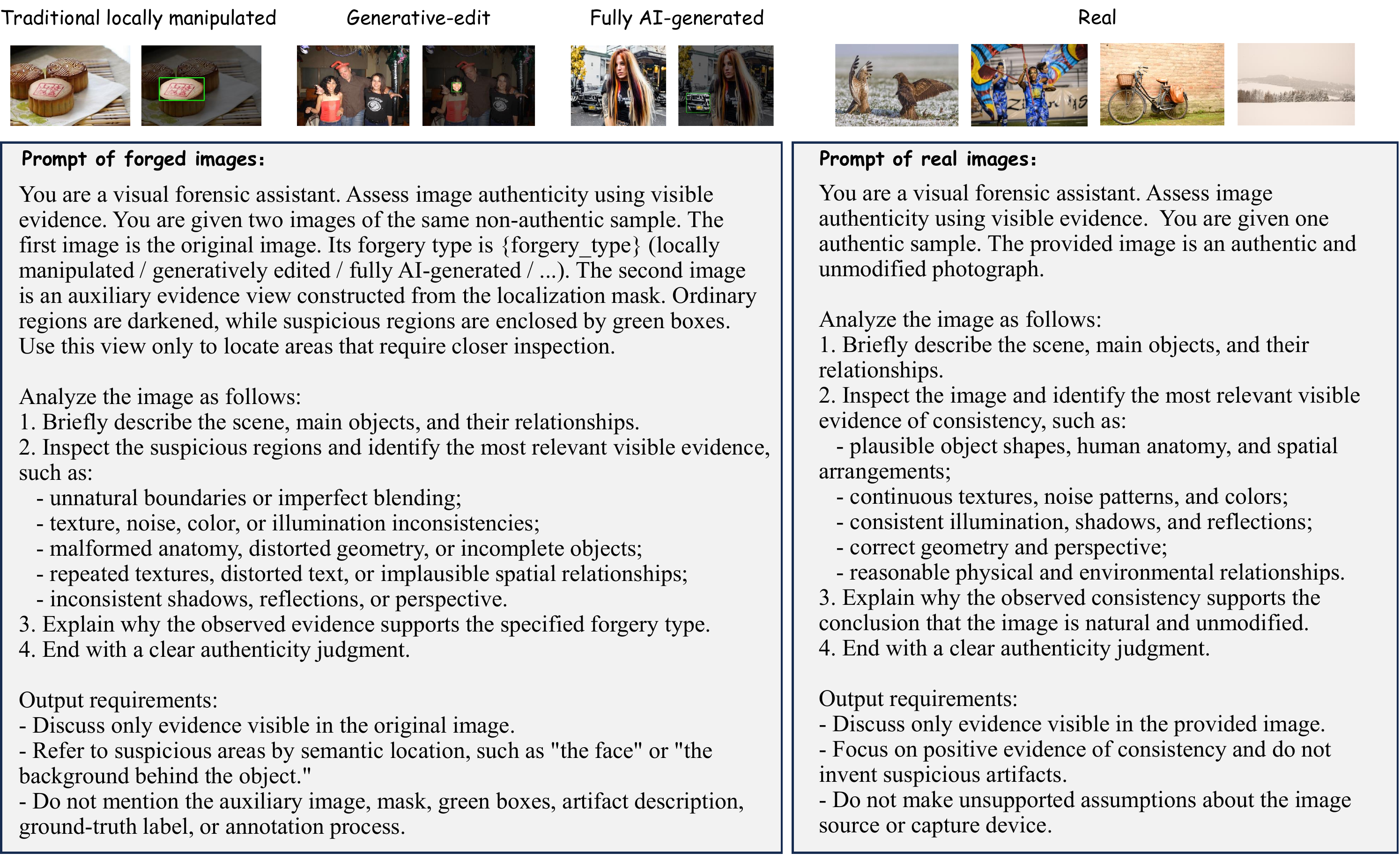}
    \caption{Prompt templates used for data construction. The forged-image prompt directs the model to examine suspicious regions and explain the observed inconsistencies, whereas the real-image prompt guides it to assess overall visual and physical consistency.}
    \label{fig:data_pipeline}
\end{figure}

\paragraph{Step 2: Generate the text analysis.}
We use Qwen3-VL-235B-A22B-Instruct \citep{qwen3vl} to generate an authenticity analysis for each image. For forged samples, we create an auxiliary evidence view by darkening the unmarked background and outlining masked regions with green bounding boxes. This view preserves the content and spatial context of suspicious regions and directs the model's attention to them. Qwen3-VL receives both the original image and the auxiliary view for forged samples, and only the original image for real samples.

As shown in Fig.~\ref{fig:data_pipeline}, separate prompt templates are used for forged and real images. The forged-image prompt specifies the forgery type and asks the model to explain visible boundary, texture, lighting, structural, or spatial inconsistencies before making an authenticity judgment. The real-image prompt instead checks whether the scene is visually and physically consistent. All responses must rely only on evidence visible in the original image and must not mention masks, bounding boxes, auxiliary views, or the annotation process. The resulting analysis can therefore be used directly as text supervision. We then manually prepend an authenticity judgment, either \textit{real} or \textit{forgery}, to each generated analysis.

\paragraph{Step 3: Manual quality control.}
Following prior data-curation practices \citep{wen2025fakevlm,kang2025legion}, we apply a multi-stage quality-control procedure. We first perform rule-based checks to ensure the prepended authenticity judgment agrees with the source label, the response follows the required format, and it contains no references to masks, bounding boxes, or auxiliary views. We then verify the analysis against the original images and annotations to identify apparent mismatches. For forged images, the reported anomalies are checked for consistency with the visible content and localized regions; for real images, the analysis is checked for unsupported suspicious evidence. Samples that fail these checks are regenerated, while ambiguous cases are manually reviewed. We retain samples that satisfy these checks.

\subsubsection{Training Configuration}

Our Progressive Evidence Training consists of two stages: \emph{Cross-Evidence Gated Alignment} and \emph{Capability Refinement}. In Stage 1, the scheduled gate gradually increases the strength of cross-stream interaction, allowing the fine-grained and logical streams to progressively adapt to and integrate information from each other. Stage 2 further strengthens the model through two output-specific refinement steps, language-specialized training and localization-specialized training, thereby enhancing its image forgery detection capability. Tab.~\ref{tab:supp_training_configuration} summarizes the settings for all training runs. The complete training process takes approximately three days on eight NVIDIA RTX 4090 GPUs.

\begin{table}[!htbp]
\setlength{\abovecaptionskip}{2pt} %
\setlength{\belowcaptionskip}{0pt} %
\caption{Detailed configurations and loss weights for Progressive Evidence Training. The table outlines the specific hyperparameter settings used throughout training, including the trainable parameters, dataset scale, loss weights, and optimization schedule. These configurations reflect the transition from joint cross-evidence gated alignment to capability refinement of language and localization capabilities.}
\label{tab:supp_training_configuration}
\centering
\fontsize{8}{9.5}\selectfont
\setlength{\tabcolsep}{2pt}
\renewcommand{\arraystretch}{1.18}
\begin{tabularx}{\linewidth}{@{}
  >{\raggedright\arraybackslash}p{1.95cm}
  >{\centering\arraybackslash}p{0.80cm}
  >{\raggedright\arraybackslash}X
  @{\hspace{2pt}}
  >{\raggedright\arraybackslash}p{1.65cm}
  @{\hspace{2pt}}
  >{\centering\arraybackslash}p{0.65cm}
  @{\hspace{2pt}}
  >{\centering\arraybackslash}p{0.65cm}
  @{\hspace{2pt}}
  >{\centering\arraybackslash}p{0.86cm}
  @{\hspace{2pt}}
  >{\centering\arraybackslash}p{0.98cm}
  @{\hspace{2pt}}
  >{\centering\arraybackslash}p{1.35cm}
  >{\centering\arraybackslash}p{0.75cm}@{}}
\toprule
Stage & Setting & Trainable parameters & Training data
& $\lambda_{\mathrm{txt}}$ & $\lambda_{\mathrm{seg}}$ & Epochs & Warmup
& Learning rate & LoRA rank \\
\midrule
Stage 1: Cross-Evidence Gated Alignment
& LoRA
& $\mathcal{P}_{F\rightarrow L}$, $\mathcal{P}_{L\rightarrow F}$, fine-grained expert layers, logical expert layers, and the fine-grained expert decoder
& 110K samples with masks and analysis
& 1.0 & 1.0 & 3 & -- & $1.0\times10^{-4}$ & 512 \\
\midrule
Stage 2: Language-Specialized Training
& LoRA
& $\mathcal{P}_{F\rightarrow L}$, $\mathcal{P}_{L\rightarrow F}$, and logical expert layers
& 70K samples with analysis
& 1.0 & 0.0 & 1 & 0.05 & $1.0\times10^{-5}$ & 512 \\
\addlinespace[2pt]
Stage 2: Localization-Specialized Training
& SFT
& $\mathcal{P}_{F\rightarrow L}$, $\mathcal{P}_{L\rightarrow F}$, fine-grained expert layers, and the fine-grained expert decoder
& 70K samples with masks
& 0.0 & 1.0 & 1 & 0.05 & $1.0\times10^{-5}$ & -- \\
\bottomrule
\end{tabularx}
\par\vspace{-4pt} %
\end{table}

\paragraph{Stage 1: Cross-Evidence Gated Alignment.}
Stage 1 uses the 110K-sample dataset constructed in the previous section, with each sample providing both an evidence localization mask and an authenticity explanation. During this stage, we fully fine-tune the two bridging projectors $\mathcal{P}_{\mathrm{F}\rightarrow\mathrm{L}}$ and $\mathcal{P}_{\mathrm{L}\rightarrow\mathrm{F}}$, together with the fine-grained expert decoder, while applying LoRA to the Fine-Grained Expert and Logical Expert layers. All other model components remain frozen.

The cross-evidence gate controls the attention assigned to bridged features at each BES layer. At the beginning of training, the gate suppresses the bridged-key logits while leaving the native-key logits unchanged, allowing each stream to rely primarily on its pretrained representations. Following a cosine schedule, the contribution of cross-stream information gradually increases to full strength during the first 10\% of Stage 1 and remains fully enabled thereafter. We set $\epsilon=10^{-6}$ for numerical stability and $T_w=0.1T_1$, where $T_w$ is the gate warm-up length and $T_1$ is the total number of Stage 1 training steps.

\paragraph{Stage 2: Capability Refinement.}
After cross-evidence alignment, Stage 2 sequentially refines the model's two output capabilities. It first strengthens language-based authenticity judgment and analysis, and then improves evidence localization.

\emph{Language-specialized training.} We first use 70K samples from FakeClue \citep{wen2025fakevlm}, which contain a broader range of AI-generated images and expose the model to more diverse synthetic artifacts. The two cross-stream projectors and the logical expert layers are optimized with LoRA \citep{hu2022lora}, while all other modules remain frozen. This step improves authenticity judgment and the generation of coherent, evidence-grounded analyses.

\emph{Localization-specialized training.} We then select 70K samples with localization masks from the Stage 1 data. The two cross-stream projectors, the fine-grained expert layers, and the fine-grained expert decoder are optimized with supervised fine-tuning, while the language-related modules remain frozen. This step improves the accuracy and spatial precision of evidence localization without disrupting the language capability refined in the preceding step.

\FloatBarrier
\subsection{Additional Experiments}

\paragraph{Layer Pairing in Hybrid Layer Interaction.}
Tab.~\ref{tab:supp_hli_layer_pairs} specifies the exact layer pairs used by Hybrid Layer Interaction. The fine-grained stream contains $N_{\mathrm{F}}=32$ layers, and the logical stream contains $N_{\mathrm{L}}=36$ layers. Following Eqs.~\eqref{eq:hli_layers} and~\eqref{eq:hli_bes} in the main paper, every third logical layer is selected from index 2 and paired with a fine-grained layer at the corresponding relative depth. The resulting 12 interaction pairs span the two streams at multiple depths, while all remaining layers continue along their stream-specific paths. All indices are zero-based. This arrangement enables recurring BES exchanges throughout the network while allowing the intervening layers to preserve stream-specific processing, thereby supporting sufficient cross-stream collaboration without excessive coupling.

\begin{table}[!htbp]
\setlength{\abovecaptionskip}{2pt}
\caption{Specific layer pairs between the Fine-Grained Expert and Logical Expert used in Hybrid Layer Interaction. The two experts interact through 12 matched layer pairs, with zero-based layer indices.}
\label{tab:supp_hli_layer_pairs}
\centering
\small
\setlength{\tabcolsep}{4pt}
\renewcommand{\arraystretch}{1.05}

\begin{tabular}{@{}l*{12}{c}@{}}
\toprule
Interaction pair & 1 & 2 & 3 & 4 & 5 & 6 & 7 & 8 & 9 & 10 & 11 & 12 \\
\midrule
fine-grained expert layer & 1 & 4 & 7 & 9 & 12 & 15 & 17 & 20 & 23 & 25 & 28 & 31 \\
logical expert layer & 2 & 5 & 8 & 11 & 14 & 17 & 20 & 23 & 26 & 29 & 32 & 35 \\
\bottomrule
\end{tabular}
\end{table}

\begin{wrapfigure}{r}{0.5\linewidth}
\centering
\includegraphics[width=\linewidth]{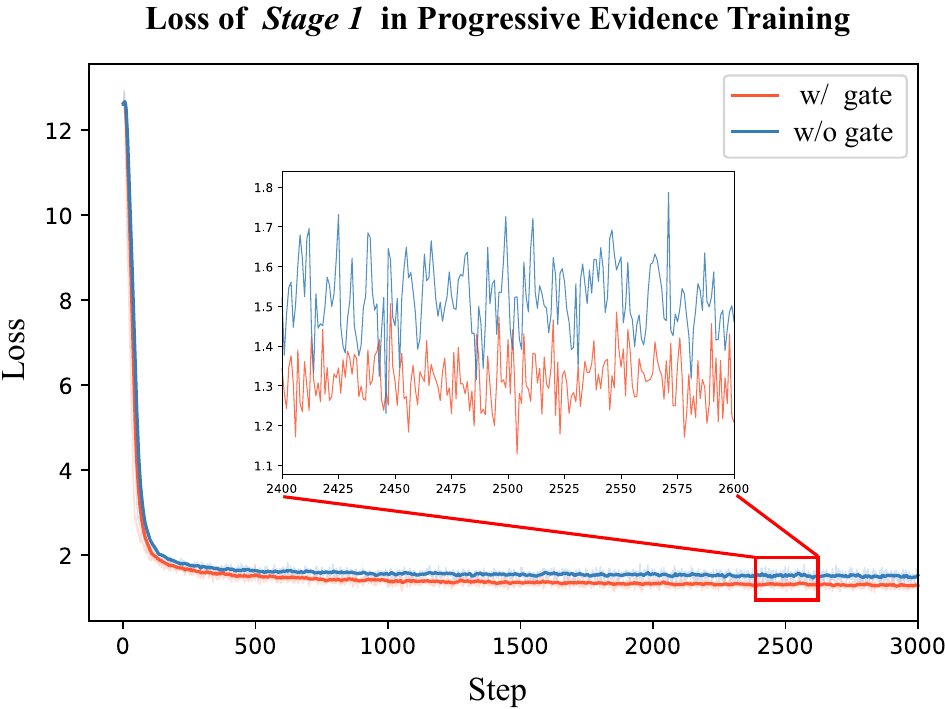}
\vspace{1pt}
\caption{Training loss during Stage 1 of Progressive Evidence Training. The orange curve corresponds to the proposed cosine-scheduled gate activation, whereas the blue curve represents full gate activation from the start of training.}
\label{fig:supp_gated_alignment_loss}
\end{wrapfigure}
\noindent\textbf{Ablation of Cross-Evidence Gated Alignment.}
To further assess the effectiveness of Gated Alignment in Stage 1 of Progressive Evidence Training, we analyze its training dynamics by comparing the proposed cosine schedule, which gradually increases the strength of BES interaction, with a setting in which the gate is fully activated from the beginning. As shown in Fig.~\ref{fig:supp_gated_alignment_loss}, both settings reduce the loss rapidly at first, but the gated variant achieves a lower loss with smaller fluctuations later in training. This suggests that directly coupling the differently pretrained streams may introduce early cross-stream interference, whereas gradual activation allows the bridging projectors and expert layers to adapt progressively to incoming information from the other stream. Consequently, the two streams can integrate evidence more effectively and achieve better coordination, supporting the motivation of Progressive Evidence Training. This process establishes an initial alignment between the two streams, providing a foundation for subsequent capability refinement.

\clearpage
\begin{figure}[H]
    \color{black}
    \hypersetup{allcolors=black}
    \centering
    \includegraphics[width=0.98\textwidth]{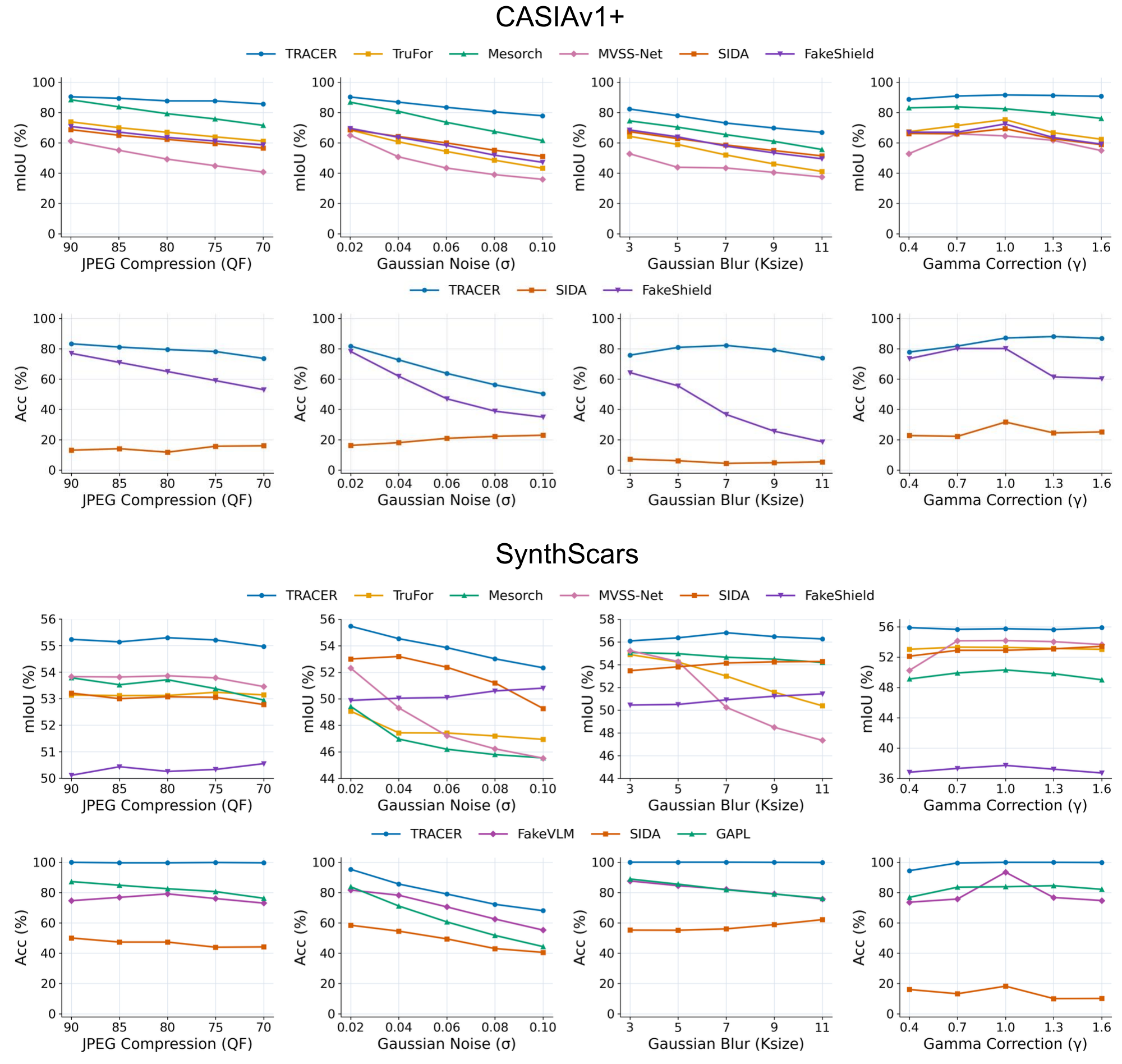}
    \caption{Illustrative comparison of TRACER with other models in terms of mIoU and Acc under four perturbations on CASIAv1+ (top) and SynthScars (bottom).}
    \label{fig:supp_robustness_comparison}
\end{figure}

\paragraph{Robustness Experiments.} We conduct robustness evaluations on CASIAv1+ \citep{chen2021mvss}, SynthScars \citep{kang2025legion}{\color{black}\hypersetup{allcolors=black,citecolor=blue}, ArtiBench \citep{park2026artiagent}}, and COCO 2017 \citep{lin2014coco}, covering locally manipulated images, fully AI-generated images {\color{black}(including those from unseen generators)}, and real images. We evaluate TRACER under four common image perturbations: JPEG compression, Gaussian noise, Gaussian blur, and gamma correction. As shown in Tab.~\ref{tab:supp_robustness}, performance is generally better preserved under JPEG compression and gamma correction, while stronger Gaussian noise and blur introduce larger variations. Fully AI-generated images remain comparatively stable under most settings, whereas locally manipulated and real images are somewhat more sensitive to certain perturbations. This difference may arise because the analysis of the latter two image types relies more heavily on fine-grained natural-image characteristics, which can be altered by common image processing. {\color{black}\hypersetup{allcolors=black,linkcolor=blue}Fig.~\ref{fig:supp_robustness_comparison} provides an illustrative comparison of TRACER with other models on CASIAv1+ and SynthScars. Across the displayed mIoU and Acc curves, TRACER generally shows favorable performance relative to the other methods under the four perturbations.}
Overall, TRACER demonstrates good robustness across the evaluated image types and perturbations.

\begin{table}[!htbp]
\vspace{-6pt}
\caption{Robustness analysis against common image distortions. We report mIoU and Acc to evaluate evidence localization and authenticity judgment capabilities, respectively, under varying levels of JPEG compression, Gaussian noise, Gaussian blur, and gamma correction.}
\label{tab:supp_robustness}
\centering
\footnotesize
\setlength{\tabcolsep}{6pt}
\renewcommand{\arraystretch}{0.9}
\begin{tabular}{lccccccc}
\toprule
\multirow{2}{*}{Perturbation}
& \multicolumn{2}{c}{CASIAv1+}
& \multicolumn{2}{c}{SynthScars}
& \multicolumn{2}{c}{{\color{black} ArtiBench}}
& \multicolumn{1}{c}{COCO} \\
\cmidrule(lr){2-3}
\cmidrule(lr){4-5}
\cmidrule(lr){6-7}
\cmidrule(lr){8-8}
& mIoU & Acc & mIoU & Acc & {\color{black} mIoU} & {\color{black} Acc} & Acc \\
\midrule
No perturbation & 0.916 & 0.886 & 0.560 & 0.999
& {\color{black} 0.499} & {\color{black} 0.986} & 0.872 \\
\midrule

JPEG Comp. (QF $= 90$) & 0.904 & 0.833 & 0.552 & 0.999
& {\color{black} 0.483} & {\color{black} 0.992} & 0.845 \\
JPEG Comp. (QF $= 80$) & 0.876 & 0.795 & 0.553 & 0.996
& {\color{black} 0.485} & {\color{black} 0.990} & 0.718 \\
JPEG Comp. (QF $= 70$) & 0.856 & 0.736 & 0.550 & 0.996
& {\color{black} 0.484} & {\color{black} 0.992} & 0.573 \\
\midrule

Gaussian Noise ($\sigma = 0.02$) & 0.902 & 0.817 & 0.555 & 0.953
& {\color{black} 0.473} & {\color{black} 0.922} & 0.971 \\
Gaussian Noise ($\sigma = 0.06$) & 0.834 & 0.637 & 0.539 & 0.790
& {\color{black} 0.468} & {\color{black} 0.682} & 0.975 \\
Gaussian Noise ($\sigma = 0.10$) & 0.778 & 0.503 & 0.523 & 0.680
& {\color{black} 0.465} & {\color{black} 0.564} & 0.972 \\
\midrule

{\color{black} Gaussian Blur (Ksize $= 3$)}
& {\color{black} 0.823} & {\color{black} 0.758}
& {\color{black} 0.561} & {\color{black} 1.000}
& {\color{black} 0.493} & {\color{black} 0.994} & {\color{black} 0.678} \\
{\color{black} Gaussian Blur (Ksize $= 5$)}
& {\color{black} 0.779} & {\color{black} 0.809}
& {\color{black} 0.564} & {\color{black} 1.000}
& {\color{black} 0.496} & {\color{black} 0.996} & {\color{black} 0.511} \\
{\color{black} Gaussian Blur (Ksize $= 7$)}
& {\color{black} 0.730} & {\color{black} 0.822}
& {\color{black} 0.568} & {\color{black} 1.000}
& {\color{black} 0.499} & {\color{black} 0.996} & {\color{black} 0.463} \\
\midrule

Gamma Correct. ($\gamma = 0.7$) & 0.908 & 0.817 & 0.557 & 0.995
& {\color{black} 0.478} & {\color{black} 0.974} & 0.953 \\
Gamma Correct. ($\gamma = 1.3$) & 0.912 & 0.880 & 0.556 & 0.999
& {\color{black} 0.482} & {\color{black} 0.988} & 0.948 \\
\bottomrule
\end{tabular}
\end{table}

\paragraph{Balanced Judgment Accuracy Across Forgery Forms.}
To assess whether authenticity judgments remain balanced when real and forged images are difficult to distinguish, we evaluate CASIAv1+ \citep{chen2021mvss}, CocoGlide \citep{guillaro2023trufor}, and PRISM \citep{bartolucci2026prism}, representing traditional local manipulation, generative editing, and fully AI-generated images, respectively. Each benchmark contains forged and real images with broadly similar distributions. Tab.~\ref{tab:supp_fake_real_accuracy} reports accuracy for each type and their mean (bAcc). Several baselines favor real-image predictions, Qwen3.7 Max \citep{alibaba2026qwen37max} correctly detects 92.8\% of real images but only 0.5\% of forged images. TRACER achieves the highest bAcc among all compared methods on all three benchmarks. These results show that TRACER better balances forgery detection and real-image recognition across distinct forgery types.

\begin{table}[!htbp]
\vspace{-6pt}
\caption{Balanced authenticity judgment across benchmarks representing diverse forgery forms, which include forged and real images with broadly similar distributions. $\mathrm{Acc}_{\mathrm{fake}}$ and $\mathrm{Acc}_{\mathrm{real}}$ are the class-wise accuracies, while bAcc is their equally weighted mean, $\tfrac{1}{2}(\mathrm{Acc}_{\mathrm{fake}}+\mathrm{Acc}_{\mathrm{real}})$. Higher is better. - indicates an unavailable result.}
\label{tab:supp_fake_real_accuracy}
\centering
\begingroup
\fontsize{8pt}{10pt}\selectfont
\setlength{\tabcolsep}{2pt}
\renewcommand{\arraystretch}{1.23}
\resizebox{\linewidth}{!}{%
\begin{tabular}{@{}l*{9}{c}@{}}
\toprule
\multirow{3}{*}{Method}
& \multicolumn{3}{c}{Trad. Local Manipulation}
& \multicolumn{3}{c}{Generative Edit}
& \multicolumn{3}{c}{Fully AI-generated} \\
\cmidrule(lr){2-4}
\cmidrule(lr){5-7}
\cmidrule(lr){8-10}
& \multicolumn{3}{c}{CASIAv1+}
& \multicolumn{3}{c}{CocoGlide}
& \multicolumn{3}{c}{PRISM} \\
& $\mathrm{Acc}_{\mathrm{fake}}$ & $\mathrm{Acc}_{\mathrm{real}}$ & bAcc
& $\mathrm{Acc}_{\mathrm{fake}}$ & $\mathrm{Acc}_{\mathrm{real}}$ & bAcc
& $\mathrm{Acc}_{\mathrm{fake}}$ & $\mathrm{Acc}_{\mathrm{real}}$ & bAcc \\
\midrule
GPT-5.5 \citep{openai2026gpt55} & .182 & \underline{.939} & .561 & .006 & .845 & .426 & \underline{.716} & .904 & \underline{.810} \\
Gemini 3.1 Pro \citep{google2026gemini31pro} & .610 & .641 & .626 & .019 & .661 & .340 & .709 & .804 & .757 \\
Qwen3.7 Max \citep{alibaba2026qwen37max} & .187 & \textbf{.955} & .571 & .005 & \textbf{.928} & .467 & .695 & .834 & .765 \\
FakeShield(22B) \citep{xu2024fakeshield} & \underline{.801} & .630 & \underline{.716} & \textbf{.843} & .059 & .451 & .058 & \underline{.964} & .511 \\
FakeVLM(7B) \citep{wen2025fakevlm} & - & .880 & - & .027 & .847 & .437 & .528 & \textbf{.996} & .762 \\
SIDA(13B) \citep{huang2024sida} & .316 & \textbf{.955} & .636 & .553 & \underline{.894} & \underline{.724} & .628 & .760 & .694 \\
\rowcolor{rowblue}
\textbf{TRACER(5B)} & \textbf{.886} & .835 & \textbf{.861} & \underline{.820} & .689 & \textbf{.755} & \textbf{.748} & \underline{.964} & \textbf{.856} \\
\specialrule{\heavyrulewidth}{0pt}{\belowbottomsep}
\end{tabular}%
}
\endgroup
\end{table}

\paragraph{False-Positive Localization on Real Images.}
Reliable anomaly evidence localization requires a model not only to identify forgery-related anomalous regions accurately but also to avoid producing spurious anomaly responses when the input is a real image. Therefore, We compare TRACER with several localization baselines on real images from COCO 2017 \citep{lin2014coco}. Each predicted probability map is thresholded at 0.5. Pixel FPR measures the proportion of pixels incorrectly predicted as anomalous over the entire test set, while Image-FAR@0.5\% measures the proportion of images whose predicted anomalous area exceeds 0.5\% of the image.
As shown in Tab.~\ref{tab:supp_authentic_false_positive}, TRACER achieves the lowest Pixel FPR and Image-FAR@0.5\% among all compared methods. Together with its strong localization performance on forged images, these results show that TRACER can accurately localize anomaly evidence in forged content while suppressing erroneous localization on real images, demonstrating its reliable anomaly evidence identification capability.

\begin{table}[!htbp]
\caption{False-positive localization on real images from COCO 2017. Pixel FPR measures the proportion of pixels incorrectly identified as anomalous, while Image-FAR@0.5\% measures the proportion of images whose predicted anomalous area exceeds 0.5\% of the image. Lower values indicate better performance for both metrics.}
\label{tab:supp_authentic_false_positive}
\centering
\begingroup
\small
\setlength{\tabcolsep}{5pt}
\renewcommand{\arraystretch}{1.20}
\begin{tabular}{lcc}
\toprule
Model & \makecell{Pixel FPR} & \makecell{Image-FAR@0.5\%} \\
\midrule
CAT-Net v2 \citep{kwon2021catnet} & 1.0304\% & 15.30\% \\
Mesorch \citep{zhu2024mesorch} & 0.7577\% & 18.64\% \\
MVSS-Net \citep{chen2021mvss} & 1.6236\% & 23.22\% \\
TruFor \citep{guillaro2023trufor} & 3.3373\% & 70.52\% \\
SAFIRE \citep{kwon2025safire} & 20.9546\% & 93.42\% \\
SIDA \citep{huang2024sida} & 1.3167\% & 13.48\% \\
FakeShield \citep{xu2024fakeshield} & 11.0985\% & 76.78\% \\
LEGION \citep{kang2025legion} & 2.5758\% & 55.18\% \\
\rowcolor{rowblue}
\textbf{TRACER} & \textbf{0.2827\%} & \textbf{9.68}\% \\
\specialrule{\heavyrulewidth}{0pt}{\belowbottomsep}
\end{tabular}
\endgroup
\vspace{-8pt}
\end{table}

\begingroup
\color{black}
\hypersetup{allcolors=black,linkcolor=blue,citecolor=blue}
\begin{samepage}
\paragraph{Explanation Quality Across MLLM and Human Judges.}
To assess the consistency of EQS across evaluators, we additionally use DeepSeek V4.1 Flash \citep{deepseekai2026deepseekv41flash} and Kimi K3.1 Pro \citep{moonshotai2026kimik31pro} with the same rubric and prompts. For human evaluation, we randomly sample 50 images from each benchmark. Five volunteers independently score each explanation in this subset using the same EQS rubric, with model identities hidden and presentation order shuffled. Human scores are averaged across raters and sampled images.
Tab.~\ref{tab:supp_eqs_cross_judge} shows broadly consistent comparative trends in the scores assigned by different MLLM judges and human raters. TRACER receives consistently high scores across the evaluated scenarios. These results support the consistency of aggregate EQS comparisons and demonstrate TRACER’s strong explanatory ability.
\par
\end{samepage}
\endgroup

\begin{table}[!htbp]
\color{black}
\hypersetup{allcolors=black,citecolor=blue}
\caption{Explanation quality assessed by additional MLLM judges and human raters using EQS. Human scores are the average of independent ratings from five volunteers.}
\label{tab:supp_eqs_cross_judge}
\centering
\begingroup
\small
\setlength{\tabcolsep}{0.5pt}
\renewcommand{\arraystretch}{1.15}
\arrayrulecolor{black}
\resizebox{\linewidth}{!}{%
\begin{tabular}{@{}l*{12}{c}@{}}
\toprule
\multirow{3}{*}{Method}
& \multicolumn{3}{c}{Trad. Local Manipulation}
& \multicolumn{3}{c}{Generative Edit}
& \multicolumn{3}{c}{Fully AI-generated}
& \multicolumn{3}{c}{Real} \\
\cmidrule(lr){2-4}
\cmidrule(lr){5-7}
\cmidrule(lr){8-10}
\cmidrule(lr){11-13}
& \multicolumn{3}{c}{Columbia}
& \multicolumn{3}{c}{OpenFor.}
& \multicolumn{3}{c}{SynthScars}
& \multicolumn{3}{c}{SITD} \\
& DeepSeek & Kimi & Human
& DeepSeek & Kimi & Human
& DeepSeek & Kimi & Human
& DeepSeek & Kimi & Human \\
\midrule
GPT-5.5 \citep{openai2026gpt55} & 6.92 & 7.23 & 8.04 & 5.08 & 6.04 & 4.24 & 6.77 & 7.29 & 7.47 & \underline{8.16} & 8.13 & 8.58 \\
Gemini 3.1 Pro \citep{google2026gemini31pro} & 7.50 & \underline{8.01} & 8.58 & 5.82 & 5.77 & 4.76 & \underline{7.05} & \textbf{7.85} & 8.10 & 8.08 & \underline{8.35} & \underline{8.69} \\
Qwen3.7 Max \citep{alibaba2026qwen37max} & \underline{7.92} & 7.98 & \underline{8.81} & 6.23 & 6.15 & 5.40 & 6.00 & 7.38 & 7.13 & 7.84 & 7.08 & 8.13 \\
FakeShield \citep{xu2024fakeshield} & 5.08 & 5.69 & 4.84 & 6.77 & \underline{7.46} & 6.05 & - & - & - & 6.18 & 6.42 & 7.41 \\
FakeVLM \citep{wen2025fakevlm} & - & - & - & \underline{7.54} & 7.31 & \underline{8.44} & 6.77 & 6.08 & \textbf{8.47} & 6.78 & 6.72 & 7.88 \\
SIDA \citep{huang2024sida} & 4.09 & 5.92 & 4.51 & 5.54 & 5.77 & 3.92 & 4.85 & 4.13 & 3.41 & 5.28 & 5.71 & 6.70 \\
\rowcolor{rowblue}
\textbf{TRACER} & \textbf{8.42} & \textbf{8.16} & \textbf{9.12} & \textbf{8.13} & \textbf{7.95} & \textbf{8.97} & \textbf{7.85} & \underline{7.74} & \underline{8.32} & \textbf{8.65} & \textbf{8.47} & \textbf{8.86} \\
\specialrule{\heavyrulewidth}{0pt}{\belowbottomsep}
\end{tabular}%
}
\arrayrulecolor{black} %
\endgroup
\end{table}

\begingroup
\color{black}
\hypersetup{allcolors=black,linkcolor=blue,citecolor=blue}
\paragraph{Zero-Shot Generalization of Evidence Localization.}
We further evaluate localization on the image benchmarks SafeIMG \citep{wang2026safeimg} and ArtiBench \citep{park2026artiagent}, as well as the video benchmarks GeneVA \citep{kang2026geneva} and ViF-Bench \citep{li2026skyra}. These benchmarks consist of outputs from generators unseen during our training, such as GPT Image 2 \citep{openai2026gptimage2}, Qwen-Image \citep{wu2025qwenimage}, and Nano-Banana \citep{google2025nanobanana}, with human-annotated anomaly regions. As shown in Tab.~\ref{tab:supp_zero_shot_localization}, TRACER achieves the highest average mIoU and F1 across these benchmarks, ranking first or second on every individual metric. These results provide further evidence of TRACER's zero-shot generalization from the perspective of anomaly evidence localization.
\par
\endgroup

\begin{table}[!htbp]
\color{black}
\hypersetup{allcolors=black,citecolor=blue}
\caption{Zero-shot evidence localization on image and video benchmarks. All methods are trained on the same data as TRACER. We report mIoU and F1 to evaluate evidence localization capabilities.}
\label{tab:supp_zero_shot_localization}
\centering
\begingroup
\small
\setlength{\tabcolsep}{4pt}
\renewcommand{\arraystretch}{1.1}
\arrayrulecolor{black}
\resizebox{\linewidth}{!}{%
\begin{tabular}{@{}l*{10}{c}@{}}
\toprule
\multirow{3}{*}[-2pt]{Method}
& \multicolumn{4}{c}{Image}
& \multicolumn{4}{c}{Video}
& \multicolumn{2}{c}{\multirow{2}{*}[-2pt]{AVE}} \\
\cmidrule(lr){2-5}
\cmidrule(lr){6-9}
& \multicolumn{2}{c}{SafeIMG}
& \multicolumn{2}{c}{ArtiBench}
& \multicolumn{2}{c}{GeneVA}
& \multicolumn{2}{c}{ViF-Bench}
& \multicolumn{2}{c}{} \\
\cmidrule(lr){2-3}
\cmidrule(lr){4-5}
\cmidrule(lr){6-7}
\cmidrule(lr){8-9}
\cmidrule(lr){10-11}
& mIoU & F1 & mIoU & F1
& mIoU & F1 & mIoU & F1 & mIoU & F1 \\
\midrule
MVSS-Net \citep{chen2021mvss} & .466 & .108 & .442 & .164 & .472 & .342 & .425 & .362 & .451 & .244 \\
DetectiveSAM \citep{lek2026detectivesam} & .466 & .108 & .404 & .133 & .425 & .342 & \underline{.438} & .347 & .433 & .232 \\
TruFor \citep{guillaro2023trufor} & .468 & \textbf{.124} & .460 & \underline{.193} & .485 & .345 & .429 & .352 & .461 & .253 \\
CAT-Net v2 \citep{kwon2021catnet} & \underline{.470} & .111 & .486 & .156 & .474 & .371 & .422 & .372 & .463 & .252 \\
SAFIRE \citep{kwon2025safire} & .232 & .112 & .363 & .170 & .389 & .326 & .354 & .364 & .334 & .243 \\
Mesorch \citep{zhu2024mesorch} & .426 & .101 & .470 & .159 & .477 & .318 & .404 & .357 & .444 & .234 \\
LISA-7B \citep{lai2023lisa} & .446 & .108 & .456 & .166 & .412 & .326 & .404 & .362 & .430 & .240 \\
FakeShield \citep{xu2024fakeshield} & .436 & .109 & .484 & .166 & .423 & .328 & .418 & .362 & .440 & .241 \\
LEGION \citep{kang2025legion} & .468 & .115 & .494 & .168 & \underline{.494} & \underline{.376} & .435 & \underline{.389} & \underline{.473} & \underline{.262} \\
SIDA \citep{huang2024sida} & .407 & .108 & \textbf{.503} & .185 & .475 & .327 & .419 & .356 & .451 & .244 \\
\rowcolor{rowblue}
\textbf{TRACER} & \textbf{.487} & \underline{.120} & \underline{.499} & \textbf{.215} & \textbf{.503} & \textbf{.394} & \textbf{.447} & \textbf{.396} & \textbf{.484} & \textbf{.281} \\
\specialrule{\heavyrulewidth}{0pt}{\belowbottomsep}
\end{tabular}%
}
\arrayrulecolor{black} %
\endgroup
\end{table}

\subsection{More Visualization Examples}

We provide additional qualitative examples to illustrate TRACER's anomaly evidence localization and complete image detection capabilities.

\begin{figure}[!htbp]
    \centering
    \includegraphics[width=1\textwidth]{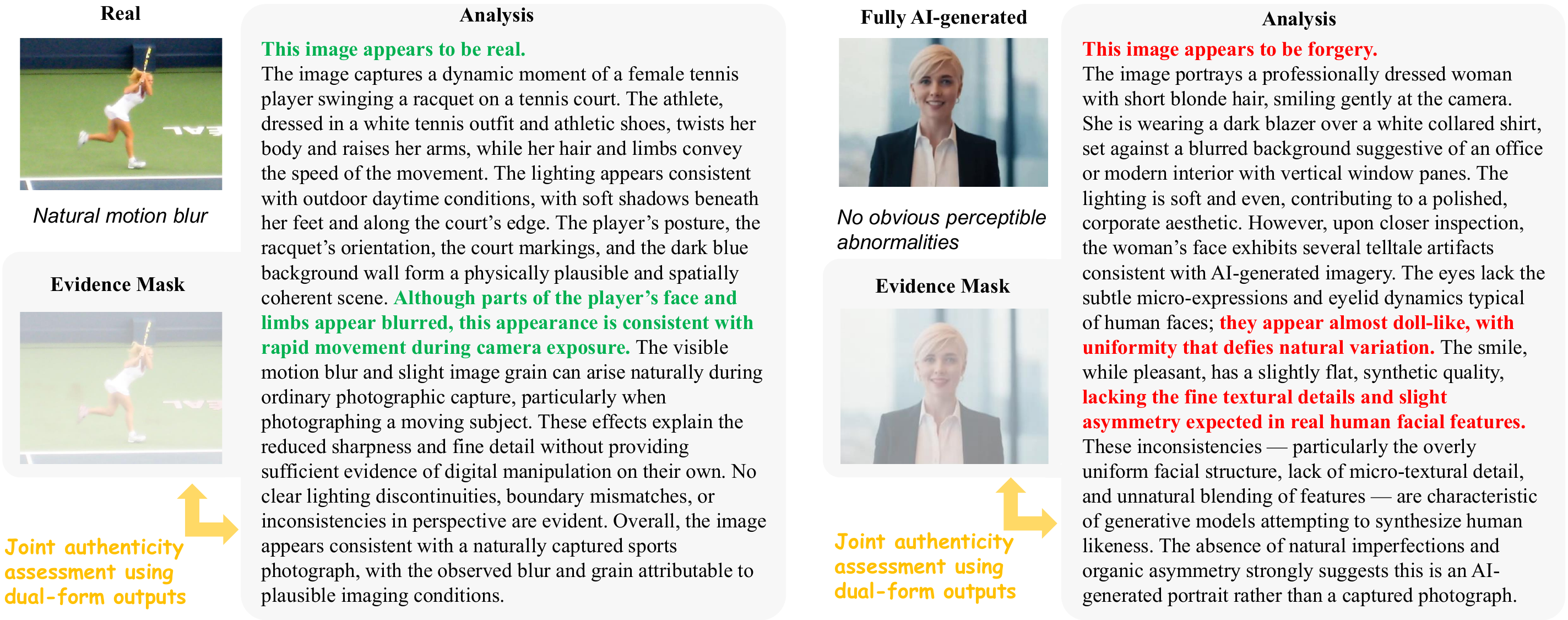}
    \caption{Ambiguous cases for visual authenticity assessment. Left: a real image with natural motion blur. Right: a fully AI-generated portrait without obvious perceptual anomalies.}
    \label{fig:supp_extreme_cases}
\end{figure}

\paragraph{Dual-Assessment in Ambiguous Cases.}
Fig.~\ref{fig:supp_extreme_cases} shows that real images can contain capture-induced artifacts such as motion blur, while synthetic images may have no obvious perceptual anomalies. These cases illustrate the limitations of relying on a single evidence view and motivate TRACER's collaborative modeling of fine-grained and logical evidence, allowing visual details to be assessed alongside scene context. The model provides two output forms, an evidence mask at the visual level and a textual analysis at the language level, which jointly support authenticity assessment. In particular, an empty or weak mask does not establish authenticity or rule out forgery-related cues, which may be subtle, spatially diffuse, or difficult to delineate as a region. The textual analysis provides a complementary way to discuss these cues and to interpret unusual appearances in context. Together, these outputs provide users with a more comprehensive basis for assessing authenticity, including cases where conspicuous local anomalies are absent or potentially misleading.

\begin{figure}
    \centering
    \includegraphics[width=1\textwidth]{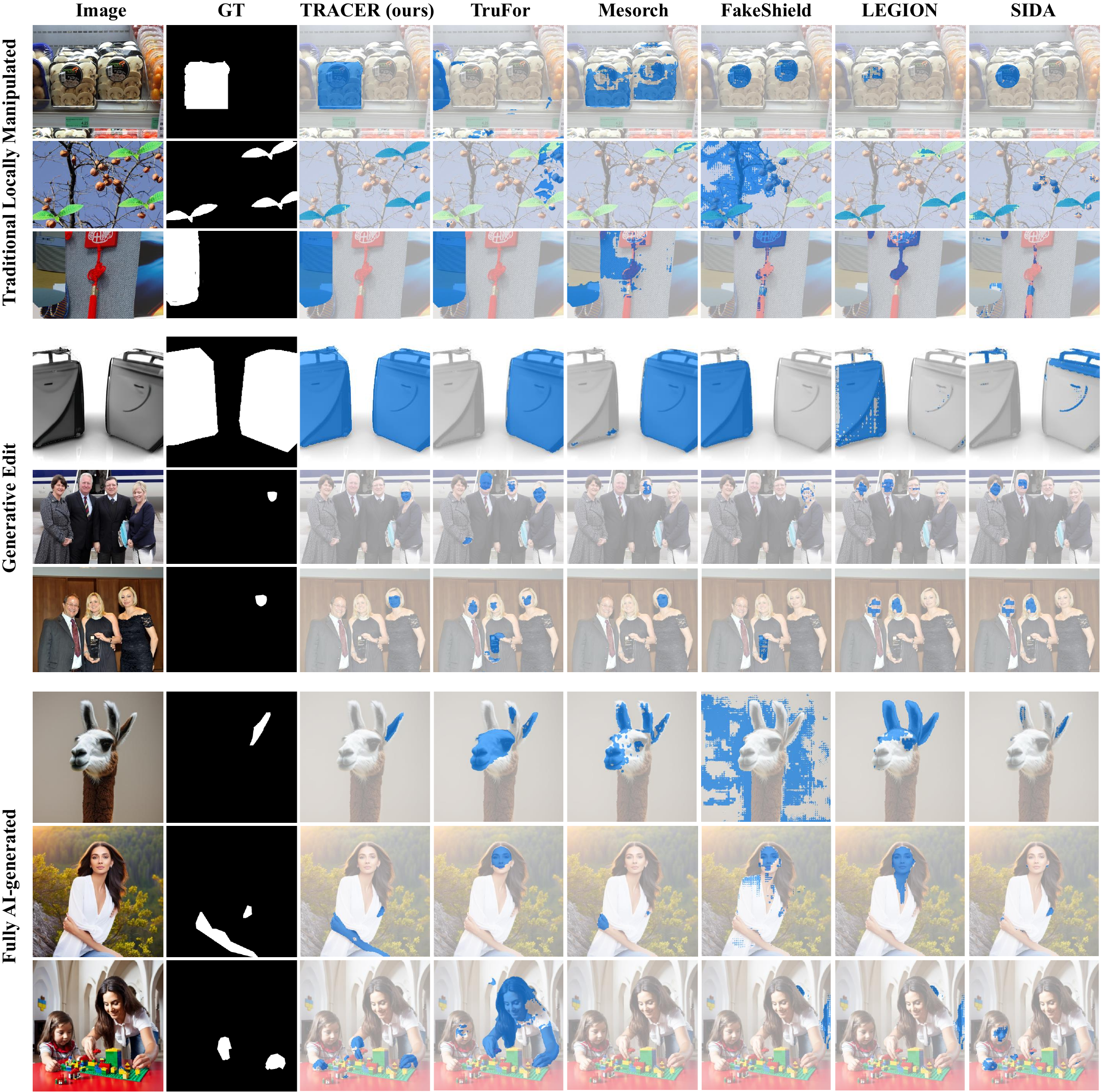}
    \caption{Qualitative comparison of anomaly evidence localization across traditional local manipulation, generative editing, and fully AI-generated images. All compared models are fine-tuned on the same training data as TRACER.}
    \label{fig:supp_mask_visualization}
\end{figure}

\paragraph{Comparison of Evidence Localization Methods.} Fig.~\ref{fig:supp_mask_visualization} presents representative cases comparing TRACER with TruFor \citep{guillaro2023trufor}, Mesorch \citep{zhu2024mesorch}, FakeShield \citep{xu2024fakeshield}, LEGION \citep{kang2025legion}, and SIDA \citep{huang2024sida} across diverse forgery scenarios. Across these forgery forms, TRACER consistently localizes anomaly evidence more accurately and produces masks that align more closely with the ground truth, while competing methods exhibit more missed or incorrectly localized regions. For example, in the generative-editing case involving two suitcases, TRACER accurately localizes both edited objects with well-aligned boundaries, whereas most competing methods either miss one of the suitcases or produce incomplete and noisy masks. These results demonstrate the clear advantage of TRACER in unified anomaly evidence localization.

\begin{figure}
    \centering
    \includegraphics[width=1\textwidth]{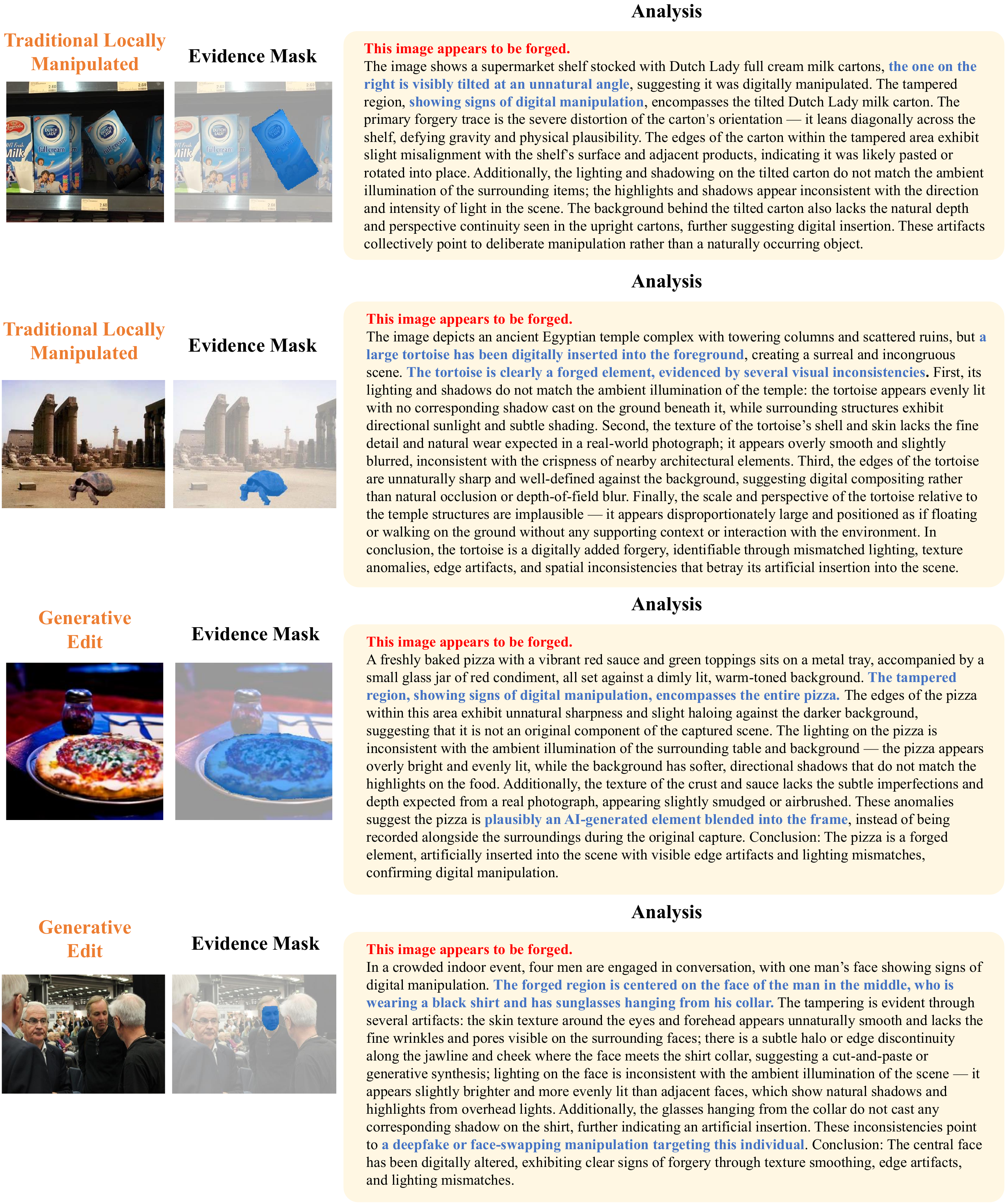}
    \caption{Complete outputs from TRACER for traditional local manipulations and generative edits, including predicted evidence masks, authenticity judgments, and corresponding analyses.}
    \label{fig:supp_complete_visualization_1}
\end{figure}

\begin{figure}
    \centering
    \includegraphics[width=1\textwidth]{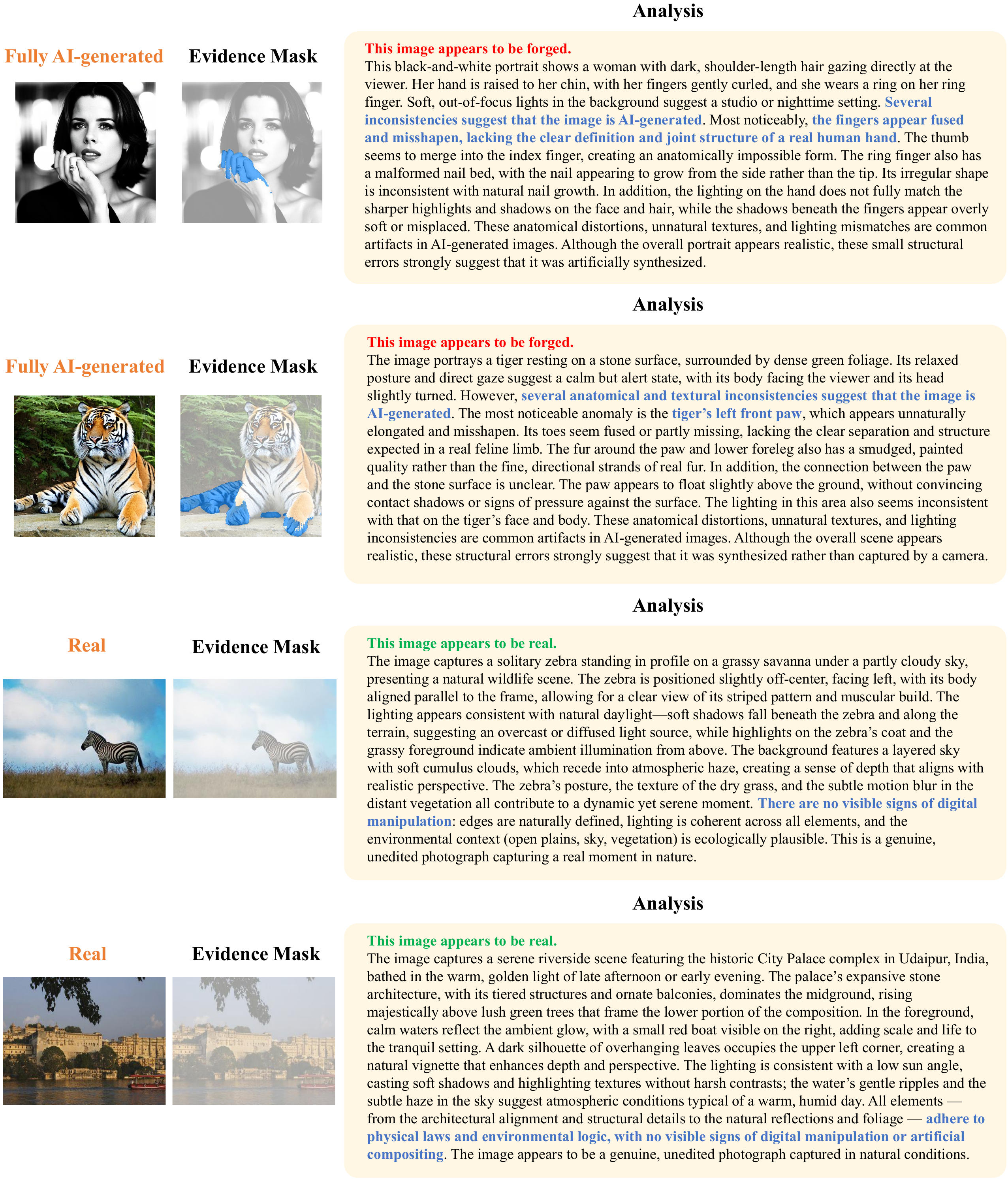}
    \caption{Complete outputs from TRACER for fully AI-generated and real images, including predicted evidence masks, authenticity judgments, and corresponding analyses.}
    \label{fig:supp_complete_visualization_2}
\end{figure}

\FloatBarrier
\paragraph{Image Forgery Detection Capabilities.} Fig.~\ref{fig:supp_complete_visualization_1} and~\ref{fig:supp_complete_visualization_2} demonstrate TRACER's comprehensive image forgery detection capabilities across diverse forgery scenarios and authentic-image settings. For each input, TRACER jointly provides an anomaly evidence mask, an authenticity judgment, and an evidence-grounded analysis. For example, in the locally manipulated milk-carton image, TRACER accurately localizes the tilted carton and associates its forgery judgment with the object's implausible orientation and visual inconsistencies. In the fully AI-generated portrait, TRACER correctly identifies the image as forged, localizes the malformed fingers, and attributes its judgment to the corresponding anatomical inconsistencies. Together, these complementary forms of evidence enable TRACER to assess image authenticity from multiple perspectives, supporting comprehensive and practical forensic detection.

\begin{figure}
    \centering
    \includegraphics[width=1\textwidth]{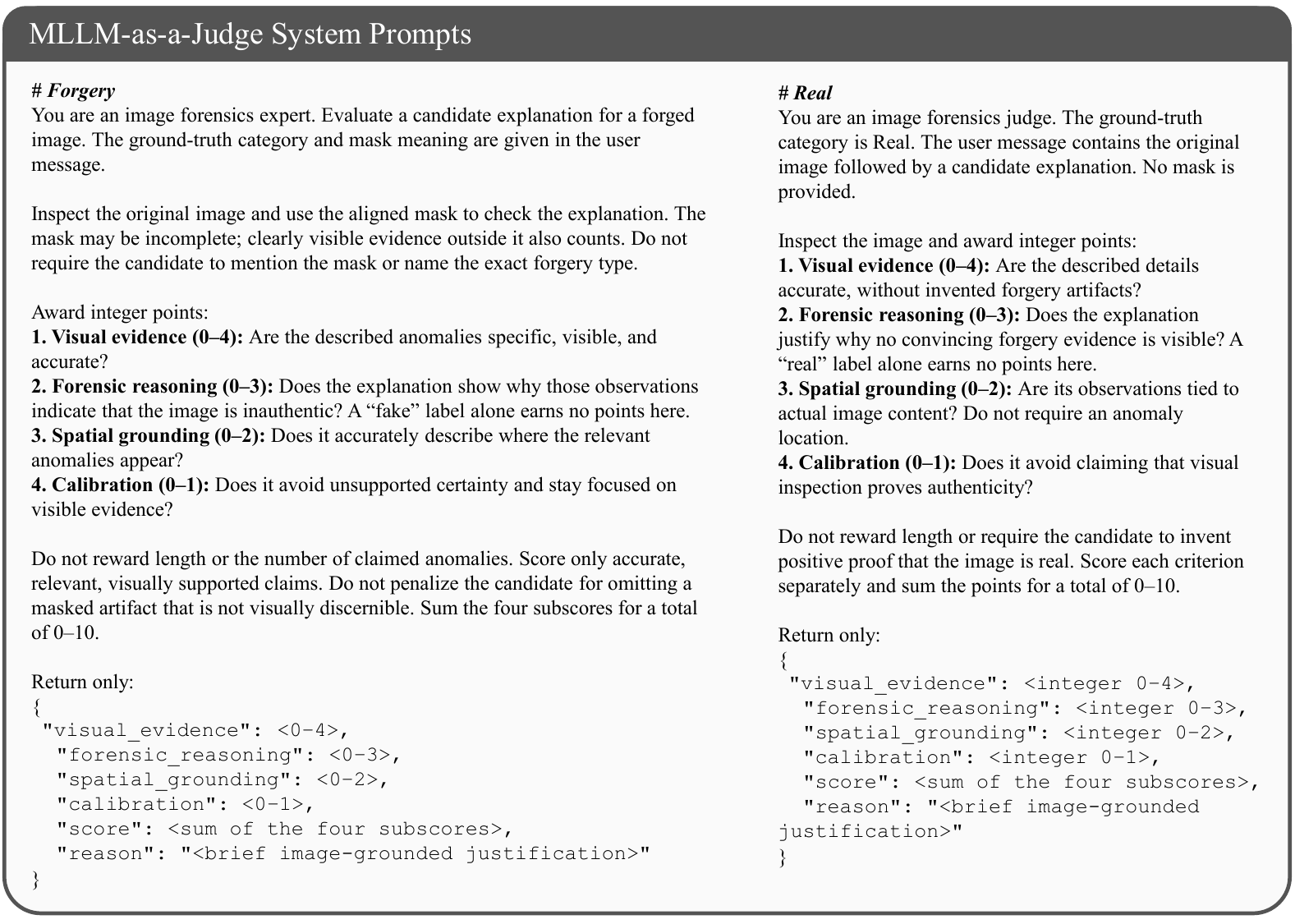}
    \caption{System prompts for evaluating Explanation Quality Score (EQS) with an MLLM judge. }
    \label{fig:supp_mllm_as_judge}
\end{figure}

\paragraph{MLLM-as-a-Judge Evaluation of Explanation Quality.} Fig.~\ref{fig:supp_mllm_as_judge} shows the system prompts used to calculate the Explanation Quality Score (EQS) in Tab.~\ref{lab:language-extra-level} of the main paper. For forged images, the model receives the original image, the ground-truth forgery category and aligned evidence mask, and the candidate explanation. And for real images, it receives the original image and candidate explanation without a mask. Separate prompts score visual evidence, forensic reasoning, spatial grounding, and calibration, with the four subscores summed to a 0--10 EQS for a comprehensive evaluation of anomaly analysis capability.
{\color{black}\hypersetup{allcolors=black,citecolor=blue}
The rubric draws on AIGI-Holmes \citep{zhou2025aigiholmes} and FakeShield \citep{xu2024fakeshield}, emphasizing clear, accurate explanations grounded in anomalous regions within the image. We adapt these principles into task-specific weights: visual evidence (0--4), forensic reasoning (0--3), spatial grounding (0--2), and calibration (0--1). This allocation prioritizes accurate observations and their forensic justification, while rewarding spatial specificity and discouraging unsupported certainty. For real images, the corresponding criteria reward grounded observations and cautious reasoning without encouraging invented anomalies.
\par}

\clearpage

\end{document}